%% file: iclr2027_conference.tex
\documentclass{article} 
\usepackage{iclr2027_conference,times}

\input{math_commands.tex}

\usepackage[hidelinks]{hyperref}
\usepackage{url}
\usepackage{algorithm, algorithmic}
\usepackage{graphicx}
\usepackage{tikz}
\usetikzlibrary{positioning,fit,arrows.meta}
\usepackage{subcaption}
\usepackage{amsthm}
\newtheorem{proposition}{Proposition}
\usepackage{comment}
\usepackage{booktabs}
\usepackage{titletoc}

\usepackage{xcolor}
\definecolor{heuristicorange}{RGB}{220,120,20}

\newcounter{researchquestion}

\newcommand{\RQ}[2]{%
    \refstepcounter{researchquestion}%
    \textbf{Q\theresearchquestion: #1}%
    \label{#2}%
}

\newcommand{\qref}[1]{%
    \hyperref[#1]{Q\ref*{#1}}%
}

\title{Capturing Inter-Task Reinforcement Learning Dynamics for Adaptive Task-Sampling}

\author{
  \begin{tabular}{@{}llll@{}}
    Rodrigo Coelho$^{1,2,*}$    & Ahmed Hendawy$^{3,4}$         & Georg Kruse$^{1}$            & Carlo D'Eramo$^{2}$ \\
  \end{tabular} \\[6pt]
  \textnormal{$^{1}$Fraunhofer IISB, Germany} \\ 
  \textnormal{$^{2}$Center for Artificial Intelligence and Data Science, University of Würzburg} \\
  \textnormal{$^{3}$Technische Universität Darmstadt, Germany} \\
  \textnormal{$^{4}$Hessian Center for Artificial Intelligence (Hessian.ai), Germany}
}

\iclrfinalcopy 
\begin{document}

\maketitle
\lhead{}

\renewcommand{\thefootnote}{\fnsymbol{footnote}}
\footnotetext[1]{Corresponding authors}
\renewcommand{\thefootnote}{\arabic{footnote}}

\begin{abstract}

Multi-Task Reinforcement Learning (MTRL) trains a single agent on multiple tasks simultaneously, potentially improving performance and sample efficiency through positive transfer. However, MTRL suffers from \textit{imbalanced learning}: tasks progress at different rates and may interfere with one another. Prior work addresses this problem using specialized task-sampling strategies that prescribe, \textit{a priori}, how experience should be allocated across tasks. We instead argue that task-sampling strategies should be learned directly from data. For that end, we introduce DynATS, a learned sampler that captures inter-task learning \textbf{D}ynamics for \textbf{A}daptive \textbf{T}ask \textbf{S}ampling. DynATS is trained across sets of tasks using Evolution Strategies to maximize the performance of the multi-task agent as a whole. On MTRL problems, DynATS outperforms existing sampling strategies in sample efficiency, on average. By construction, DynATS transfers seamlessly across task distributions and domains. We transfer a learned sampler trained only on discrete, grid-based task sets to unseen task sets from the same distribution and to unseen continuous-control tasks in MuJoCo and Meta-World, demonstrating that the learned strategies can generalize beyond the environments on which they were trained.

\end{abstract}

\section{Introduction}

Multi-Task Reinforcement Learning (MTRL) extends Reinforcement Learning (RL) \citep{sutton_barto} to learning several tasks jointly with a shared agent, enabling transfer of experience and representations and, when transfer is beneficial, improving both performance and sample-efficiency \citep{sample_complexity_MTRL, deramo2024sharingknowledgemultitaskdeep}. However, the shared agent can also suffer from negative interference: updates that benefit one task may harm others. Most prior work addresses this through specialized architectures \citep{soft_modularization, pmlr-v139-sodhani21a, paco, hendawy2024multitask} or optimization methods that mitigate conflicting gradients and balance task losses \citep{chen2018gradnormgradientnormalizationadaptive, gradient_surgery, conflict_gradient, navon2022multi, FAMO}.

An alternative approach is to focus on \emph{which tasks generate the experience used for learning}. Since all tasks update a shared policy, collecting data from one task can affect performance on all others. Uniform sampling allocates the same budget to every task, even though their usefulness may differ and change throughout training. Existing adaptive sampling methods outperform uniform sampling by prioritizing, for example, tasks with higher TD-error of Bellman updates \citep{PRISM}, harder tasks \citep{hard_first} or tasks furthest from a target performance \citep{corrado2026distributionallyrobustmultitaskreinforcement}. However, these methods specify a priori what makes a task worth sampling. This can be restrictive for two reasons: (i.) the most useful strategy may change throughout a single training run, and (ii.) different task sets may benefit from different, potentially even opposing, strategies. This motivates learning the sampling strategy itself from data rather than choosing it a priori.

\begin{figure}
    \centering
    \includegraphics[width=\linewidth]{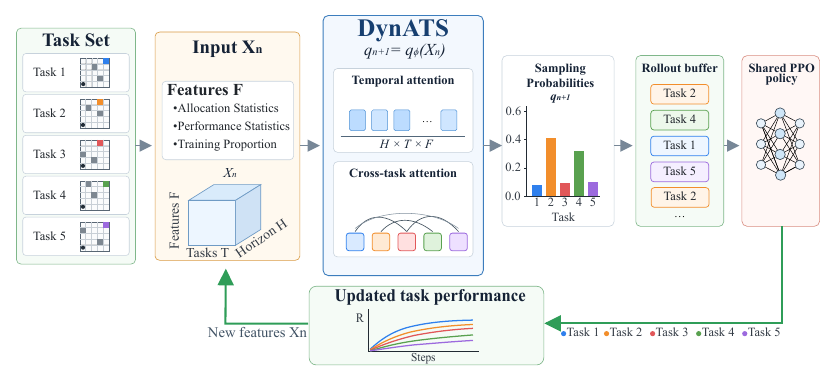}
    \caption{
Overview of DynATS. At PPO epoch $n$, tasks are sampled according to the current distribution $q_n$ until the rollout buffer is full, after which the
shared policy is updated. The resulting task-level learning state
$X_n$ is computed from generic statistics collected during training. DynATS
processes the temporal history of these statistics and exchanges information
across tasks through cross-task attention to produce the sampling distribution
$q_{n+1}$ for the next PPO epoch. The procedure repeats until PPO training is complete.
}
\label{fig:method}
\end{figure}

In this paper, we treat task-sampling as a dynamic decision problem whose objective is to improve the multi-task agent as a whole. The main challenge is that the value of sampling a task is not directly known: it depends on how the resulting experience affects the shared policy, and this effect may only become apparent after many policy updates. Moreover, the relevant learning dynamics can change throughout training and across task sets. Therefore, we propose \textbf{DynATS}, a learned sampler that captures inter-task learning \textbf{Dyn}amics for \textbf{A}daptive \textbf{T}ask \textbf{S}ampling. Due to the long horizon trajectories, we use Evolution Strategies (ES) \citep{salimans2017evolution} to learn the sampler, evaluating each candidate through a complete MTRL training run and using the resulting agent performance as fitness. ES avoids differentiating through the RL optimization process, scales naturally through parallel evaluation, and has been used for meta-optimization in meta-RL \citep{jackson2024discovering} and learned optimization for RL \citep{OPEN}.

DynATS should receive per-task learning signals, adapt its allocation throughout training, and transfer across task sets without depending on task identities or ordering. It should also exploit both the recent history of each task and the relationships between tasks. We use a Transformer \citep{attention} to satisfy these requirements: shared parameters and attention across tasks yield a permutation-equivariant mapping from task features to sampling probabilities, while temporal context allows sampling decisions to depend on the evolution of each task's learning signals. An overview of DynATS can be seen in Figure~\ref{fig:method}.

Our main \textit{contributions} are:
1) we formulate task-sampling in on-policy MTRL as a learned adaptive allocation
problem, where sampling decisions are optimized for their effect on learning
across the entire task set, and introduce DynATS, a learned task-sampler;
2) we show that DynATS can learn effective sampling strategies on a fixed
MTRL task set and outperform existing adaptive sampling methods; and
3) we show that DynATS can train a task-sampler across distributions of task
sets and subsequently transfer zero-shot to held-out task sets, to sets
containing more tasks than those seen during training, and even across domains.
In particular, we train DynATS on discrete grid-based task sets and deploy it
without finetuning on continuous-control benchmarks including MuJoCo6,
Meta-World10, and Meta-World50.

\vspace{-2mm}
\section{Related Work}

\paragraph{Multi-Task Interference and Task Weighting}
Parameter sharing across tasks enables transfer but can also lead to negative interference. Prior MTRL work has addressed this challenge along two main directions. One line of work develops architectures that separate, route, or compose shared and task-specific representations \citep{soft_modularization,pmlr-v139-sodhani21a,paco,hendawy2024multitask}. However, \citet{mclean2025multi} show that simply scaling up standard feedforward networks can match or even outperform these specialized architectures. Another line of work focuses on optimization methods that mitigate conflicting gradients, balance task losses, or optimize multi-task scalarizations \citep{gradient_surgery,conflict_gradient,navon2022multi,FAMO,royer2023scalarization}. Related questions have been studied extensively in supervised multi-task learning. Dynamic Task Prioritization adjusts task weights according to evolving task difficulty \citep{guo2018dynamic}, while work on task relationships studies which tasks benefit from being learned together \citep{standley2020which}. Auto-$\lambda$ goes further by meta-learning task weights that vary throughout training \citep{liu2022autolambda}. These methods primarily control how available task data contributes to optimization. Instead, we control which tasks generate the experience used for learning.

\vspace{-2mm}
\paragraph{Curriculum Learning and Task-Selection Outside MTRL}
Task selection has a long history in curriculum learning (CL)
\citep{bengio_cl,matiisen2017teacherstudentcurriculumlearning,portelas20a}, e.g. \citet{graves2017automated} formulate curriculum selection as a non-stationary bandit problem. However, CL methods typically aim at learning a target complex task via positive transfer from focusing on easier sub-tasks first. We instead focus on MTRL, where tasks may also exhibit negative interference, such that an easy-tasks-first approach may not be suitable, as shown by \cite{hard_first}. Task sampling has also been researched outside MTRL, e.g. \citet{meta_learning_scheduler} train a neural scheduler to select meta-training tasks. A closely related problem has recently emerged in language-model training, where a fixed budget must be allocated across different data domains. DoReMi learns domain mixture weights using a proxy model \citep{xie2023doremi}, Skill-It performs online
sampling using dependencies between skills and their learning state
\citep{chen2023skillit}, and PiKE dynamically adjusts data mixtures using inter-task gradient interactions \citep{li2025pike}.
However, these methods mix examples from existing datasets. We instead tackle task-sampling in on-policy RL, which affects both the training data and the policy that generates future data.

\paragraph{Task-Sampling in Multi-Task Reinforcement Learning}
Several methods adapt task allocation directly in MTRL.
CAMRL constructs a curriculum using asymmetric transfer between tasks
\citep{camrl}, while PRISM uses prioritized sampling with intrinsic motivation \citep{PRISM}. Hard Tasks First prioritizes tasks according to estimated difficulty \citep{hard_first}; STARS combines task-aware prioritized sampling with shared--unique representations to focus learning on poorly performing tasks \citep{lin2024shareduniquefeaturestaskawareprioritized}; more recently, DRATS prioritizes tasks according to their normalized gap from a target performance \citep{corrado2026distributionallyrobustmultitaskreinforcement}.
These approaches demonstrate the importance of non-uniform allocation, but prescribe a priori a sampling strategy. Our approach instead learns the mapping from generic training signals to sampling probabilities by optimizing their long-horizon effect on aggregate MTRL performance, allowing task priorities to vary with both the task set and the phase of training.

\paragraph{Learned Scheduling and Meta-Optimization}
Because sampling decisions affect subsequent policy updates, we optimize the scheduler through complete training trajectories. For this end, we use Evolution Strategies \citep{salimans2017evolution}, following their use for meta-optimization of RL algorithms and optimizers
\citep{jackson2024discovering,OPEN}. However, our objective is different: we learn a sampling policy instead of an update rule for the RL agent itself.

\section{Preliminaries}
\label{sec:preliminaries}

\subsection{Multi-Task Reinforcement Learning}

We model each individual task via a finite-horizon Markov Decision Process (MDP) \citep{sutton_barto}, defined by the tuple $\mathcal{M} = (\mathcal{S}, \mathcal{A}, \mathcal{P}, \mathcal{R}, \rho_0, \gamma)$. Here, $\mathcal{S}$ and $\mathcal{A}$ denote the state and action spaces; $\mathcal{P}: \mathcal{S} \times \mathcal{A} \rightarrow \Delta(\mathcal{S})$ represents the transition probability distribution; $\mathcal{R}: \mathcal{S} \times \mathcal{A} \rightarrow \mathbb{R}$ is the reward function; $\rho_0 \in \Delta(\mathcal{S})$ is the initial state distribution; and $\gamma \in [0, 1)$ the discount factor.

In the MTRL paradigm, we consider a set of $T$ distinct tasks indexed by $\mathcal{T} = \{1, \dots, T\}$. We assume a shared state space $\mathcal{S}$ across all tasks, while allowing the action space $\mathcal{A}$, transition dynamics $\mathcal{P}_i$, reward functions $\mathcal{R}_i$, and initial state distributions $\rho_{0,i}$ to vary for each task $i \in \mathcal{T}$.

Our objective is to optimize a task-conditioned policy $\pi_\theta(a|s,i)$, parameterized by $\theta$. Let $J_i(\theta)$ denote the expected discounted return achieved by $\pi_\theta$ on task $i$:
\begin{equation}
    J_i(\theta) = \mathbb{E}_{\tau \sim \pi_\theta} \left[ \sum_{t=0}^{H} \gamma^t \mathcal{R}_i(s_t, a_t) \right],
\end{equation}
where $\tau = (s_0, a_0, s_1, a_1, \dots)$ represents a trajectory generated under policy $\pi_\theta$ in task $i$, and $H$ denotes the episodic horizon. The MTRL optimization objective seeks the $\theta$ that maximizes the average performance across the entire task set:
\begin{equation}
    \max_\theta J(\theta) = \max_\theta \frac{1}{T} \sum_{i=1}^{T} J_i(\theta).
\end{equation}

\subsection{Evolution Strategies}
\label{subsec}

ES are a class of stochastic, black-box, and gradient-free optimization methods \citep{hansen2015evolution}. In our setting, ES optimizes the sampler's parameters $\phi$. At each generation, we construct a population of candidate samplers by perturbing the current parameters with Gaussian noise,
\[
\phi_k = \phi + \sigma \epsilon_k,
\qquad
\epsilon_k \sim \mathcal{N}(0,I),
\]
where $\sigma$ controls the perturbation scale. Each candidate is evaluated according to a scalar fitness $F$, and these evaluations determine the update of the population mean $\phi$.

We use OpenAI ES \citep{salimans2017evolution}, following its use for meta-optimization in prior work \citep{jackson2024discovering, OPEN}. Rather than differentiating through the evaluation procedure, OpenAI ES estimates the gradient of the Gaussian-smoothed fitness objective as
\begin{equation}
\nabla_{\phi}
\mathbb{E}_{\epsilon \sim \mathcal{N}(0,I)}
\left[F(\phi + \sigma \epsilon)\right]
=
\frac{1}{\sigma}
\mathbb{E}_{\epsilon \sim \mathcal{N}(0,I)}
\left[F(\phi + \sigma \epsilon)\epsilon\right].
\end{equation}
The expectation is approximated using the finite ES population, and we use Adam \citep{kingma2017adammethodstochasticoptimization} to update $\phi$ from the resulting estimate.

To optimize the sampler over a distribution of task sets, we adopt antithetic task-sampling \citep{jackson2024discovering}. For each perturbation $\epsilon_k$, the paired candidates $\phi+\sigma\epsilon_k$ and $\phi-\sigma\epsilon_k$ are evaluated on the same task set: the winner is assigned a fitness of $+0.5$ and the loser $-0.5$.

\section{DynATS: Learning a Multi-Task Sampler}
\label{sec:method}

In MTRL, task-sampling determines not only how frequently each task is trained but also, since parameters are shared, how experience collected from one task affects the performance on the entire task set. We therefore view task-sampling as a sequential allocation problem: \textit{at each stage of training, the goal is to allocate the interaction budget to the tasks whose data is most useful for improving the multi-task agent as a whole}.

\subsection{Problem Formulation and Theoretical Motivation}

\paragraph{MTRL Algorithm.} In this work, we focus on on-policy MTRL algorithms, due to the direct relationship between which tasks are sampled and which tasks contribute learning data to the next policy update. In off-policy algorithms (e.g. DQN \citep{mnih2013playing} or SAC \citep{haarnoja2018soft}), this relationship is more complex, since the replay buffer can contain trajectories collected under earlier task distributions and policies. This introduces the additional question of how the replay buffer should be sampled. We leave the application of DynATS to off-policy MTRL for future research.

\vspace{-2mm}
\paragraph{Problem Formulation.}
We consider multi-task PPO \citep{schulman2017proximalpolicyoptimizationalgorithms} with a shared task-conditioned policy.
At epoch $n$, each task $i$ is represented by a feature vector
$x_{n,i}\in\mathbb{R}^d$, and we denote the joint training state by
$X_n=\{x_{n,i}\}_{i=1}^{T}$. A sampler $q_\phi$, parameterized by $\phi$, maps this state to a distribution over tasks,

\begin{equation}
q_n = q_\phi(X_n)\in\Delta_T.
\end{equation}

Tasks are sampled from $q_n$ until the rollout buffer is full, after which the shared policy is updated using standard PPO. Thus, $q_\phi$ determines where the interaction budget is spent and, consequently, the distribution of experience used to update the shared policy.

\paragraph{Theoretical Motivation.}
Existing adaptive sampling strategies encode a fixed interpretation of a signal, e.g., that tasks with lower performance should be sampled more. However, the appropriate interpretation of the same signal can depend on the task set and its learning dynamics. We illustrate this limitation with a simple local allocation model.

Let $\mu_n(i)$ denote the expected local utility of allocating training to task $i$ at round $n$. For two tasks $A\in\{-1,+1\}$, an observed signal
$z_n\in\{-1,+1\}$, and
\begin{equation}
    \mu_n^\xi(A)
    =
    \frac{1}{2}+\eta\xi z_n A,
    \qquad
    \xi\in\{-1,+1\},
    \quad
    0<\eta<\frac{1}{2},
\end{equation}
the optimal allocation follows $z_n$ when $\xi=+1$ and reverses it when $\xi=-1$.

\begin{proposition}
\label{prop:fixed_rule}
For any fixed, possibly stochastic, rule $q(\cdot\mid z)$, there exists
$\xi\in\{-1,+1\}$ for which its regret relative to the best instantaneous
allocation satisfies
\begin{equation}
    R_N^\xi(q)\geq\eta N.
\end{equation}
\end{proposition}

\emph{Proof sketch.}
Let $p_n$ be the probability that the rule selects $A=z_n$. Its instantaneous regret is $2\eta(1-p_n)$ when $\xi=+1$ and $2\eta p_n$ when $\xi=-1$. The two regrets therefore sum to $2\eta$ at every round, so over $N$ rounds at least one setting incurs regret at
least $\eta N$.

The proposition is not a guarantee for our learned sampler, it simply shows that no fixed interpretation of a signal is universally good. This motivates learning sampling strategies from data by capturing the inter-task dynamics of a given task set. A complete proof and discussion of the abstraction are given in Appendix~\ref{app:theory}.

\begin{table}[t]
\centering
\small
\begin{tabular}{lll}
\hline
Group & Feature & Description \\
\hline
Allocation
& Relative Allocation & Sampling probability relative to uniform \\
& Relative Cumulative Allocation & Cumulative allocation relative to uniform \\
\hline
Performance
& Performance & Task performance normalized to a common scale \\
& Performance Change & Change in normalized performance \\
& Relative Performance & Performance relative to the other tasks \\
& Relative Performance Change & Performance change relative to the other tasks \\
\hline
Training
& Training Proportion & Fraction of the training budget used \\
\hline
\end{tabular}
\caption{Task-level features provided to DynATS.}
\label{tab:sampler_inputs}
\end{table}

\vspace{-2mm}
\subsection{Implementation}

\vspace{-1mm}
\paragraph{Input Features}
We use per-task statistics freely available during MTRL training, see Table~\ref{tab:sampler_inputs} for a summary and Appendix~\ref{app:input_features} for their definitions. They capture three aspects of the learning state: how experience has been allocated, how each task is performing, and the current phase of training. We include four performance features, two capture per-task performance metrics while the remaining two capture the same metrics but relative to the other tasks. These features include the main signals exploited by existing adaptive sampling methods, while remaining agnostic to task identity, domain and (on-policy) RL algorithm. An ablation over these inputs can be seen in Section~\ref{sec:input_ablation}.

Performance features are computed from the rollouts collected for the PPO update, requiring no additional evaluation episodes. When a task is not sampled during a PPO epoch, its latest performance estimate is carried over. To ensure DynATS can transfer to unseen task sets, these performance features must be normalized. In many MTRL benchmarks, natural reference values are available. For example, Meta-World's \citep{mclean2026meta} success rates are bounded between $0$ and $1$. Fixed reference values are not required at deployment: we show that DynATS trained using reference values remains competitive when its inputs are instead normalized using running statistics at deployment, see Section~\ref{sec:cross}. Moreover, existing adaptive sampling approaches such as DRATS \citep{corrado2026distributionallyrobustmultitaskreinforcement} and Hard Tasks First \citep{hard_first} also rely on references.

\vspace{-2mm}
\paragraph{Sampler architecture}
DynATS uses a Transformer architecture \citep{attention}. It processes a temporal context of $H$ PPO epochs for each task and uses attention across tasks to produce one logit $u_{n,i}$ per task. Parameters are shared across tasks and the mapping is permutation equivariant, allowing the same sampler to operate on different task sets. The logits define the task distribution
\begin{equation}
\tilde q_{n,i}
=
\frac{\exp(u_{n,i})}
{\sum_{j=1}^{T}\exp(u_{n,j})},
\qquad
q_{n,i}
=
m+(1-Tm)\tilde q_{n,i},
\label{eq}
\end{equation}

where $m<1/T$ enforces a minimum sampling probability. Unless stated otherwise, we use $m=1/(4T)$, preventing task starvation and keeping task-level statistics up to date. The complete training loop is summarized in Algorithm~\ref{alg:task_sampler}.

\begin{algorithm}[t]
\caption{Multi-task PPO with DynATS}
\label{alg:task_sampler}
\begin{algorithmic}[1]
\STATE Initialize $q_{1,i} \gets 1/T$ for all $i\in[T]$
\FOR{$n=1,\dots,N$}
    \STATE $\mathcal{B} \gets \emptyset$
    \WHILE{$\mathcal{B}$ is not full}
        \STATE Sample task $i \sim q_n$
        \STATE Collect rollout $\tau$ from task $i$
        \STATE $\mathcal{B} \gets \mathcal{B} \cup \{\tau\}$
    \ENDWHILE
    \STATE Update shared policy $\pi_\theta$ with PPO using $\mathcal{B}$
    \STATE Compute task features $X_n$
    \STATE $\tilde q_{n+1} \gets q_\phi(X_n)$
    \STATE $q_{n+1,i} \gets m + (1-Tm)\tilde q_{n+1,i}$ for all $i\in[T]$
\ENDFOR
\end{algorithmic}
\end{algorithm}

\paragraph{Learning the sampler}

For a sampler $q_\phi$, we initialize a MTPPO agent and train it while letting $q_\phi$ control task-sampling. Its fitness is the area under the curve (AUC) of mean normalized task performance,

\begin{equation}
F(\phi)
=
\operatorname{AUC}
\left(
\frac{1}{T}\sum_{i=1}^{T}\bar J_i(\theta_1),
\ldots,
\frac{1}{T}\sum_{i=1}^{T}\bar J_i(\theta_N)
\right),
\end{equation}

where $\bar J_i$ denotes normalized evaluation performance on task $i$. Evaluations use an equal number of episodes for every task and are used only for calculating the fitness. We optimize $F(\phi)$ with ES \citep{salimans2017evolution}, avoiding differentiation through the complete RL training process. When optimizing on a distribution of task sets, each antithetic ES pair is evaluated on the same sampled task set. We periodically evaluate the ES mean on validation task sets and retain the checkpoint with the highest validation fitness. The complete ES training procedure is given in Appendix~\ref{app:es-training}.

\vspace{-2mm}
\section{Experiments} \label{sec:experiments}

Our experiments address four questions.
\RQ{Can DynATS learn inter-task dynamics?}{Q:Q1}
We test whether it can exploit positive/negative transfer across a distribution
of task sets.
\RQ{Can we learn a sampler for a fixed MTRL task set?}{Q:Q2}
We train and evaluate DynATS on the same task set, testing whether it
outperforms existing sampling strategies.
\RQ{Can DynATS generalize to unseen task sets?}{Q:Q3}
We train DynATS on a distribution of task sets and evaluate it zero-shot on
unseen task sets from the same domain.
\RQ{Can DynATS transfer across domains?}{Q:Q4}
We train DynATS on one domain and deploy zero-shot on different domains.

\subsection{Baselines}
\label{sec:baselines}

We compare against the task-sampling baselines used in
\citet{corrado2026distributionallyrobustmultitaskreinforcement}, alongside
their proposed method DRATS. \textbf{Uniform} maintains
$q_{n,i}=1/T$ throughout training. The three adaptive baselines construct a
scalar priority $g_{n,i}$ for each task and convert these priorities into a
sampling distribution using the same KL-regularized exponentiated-gradient
update. We report the complete update rule and its hyperparameters in
Appendix~\ref{app:baseline_samplers}.

\textbf{DRATS}~\citep{corrado2026distributionallyrobustmultitaskreinforcement}
prioritizes tasks according to their normalized performance gap,
\begin{equation}
    g^{\mathrm{DRATS}}_{n,i}
    =
    \frac{
        J_i^{\mathrm{ref}}-\hat J_{n,i}
    }{
        \left|J_i^{\mathrm{ref}}-J_i^{\mathrm{rand}}\right|+\epsilon
    }.
\end{equation}

\textbf{Learning Progress (LPR)}~\citep{portelas20a}
prioritizes tasks whose observed performance is changing,
\begin{equation}
    g^{\mathrm{LPR}}_{n,i}
    =
    \left|
        \hat J_{n,i}-\hat J_{n-1,i}
    \right|.
\end{equation}

\textbf{Learning Potential (LP)}~\citep{jiang2021prioritized}
uses the mean absolute GAE magnitude,
\begin{equation}
    g^{\mathrm{LP}}_{n,i}
    =
    \mathbb{E}
    \left[
        |\hat A_t|
        \mid i
    \right],
\end{equation}
as a proxy for the remaining policy-learning signal.

Thus, these adaptive baselines share the same allocation mechanism but differ in the signal used to determine which tasks should receive additional samples. We do not include Hard Tasks First~\citep{hard_first}, as
\citet{corrado2026distributionallyrobustmultitaskreinforcement} report that DRATS consistently outperforms it in a similar setting to ours (on-policy MTRL).

\begin{figure}[t]
    \centering
    \includegraphics[width=\linewidth]{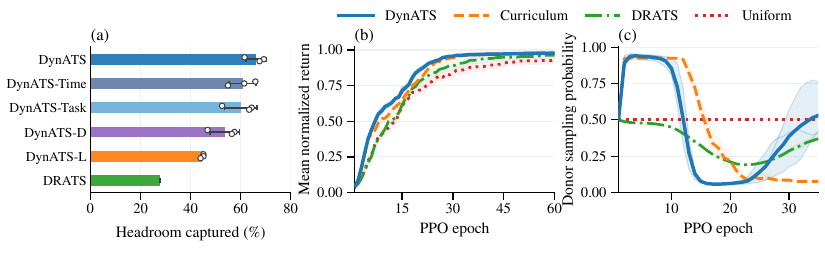}
    \caption{
        (a) Synthetic experiment comparing DynATS-Transformer (DynATS), DynATS-Transformer without temporal attention (DynATS-Time), DynATS-Transformer without task attention (DynATS-Task), DynATS-DeepSets (DynATS-D), DynATS-Linear (DynATS-L), and DRATS. All DynATS-models receive the same input features. Headroom capture is computed from mean AUC over 256 held-out task sets, relative to Uniform and the dynamic oracle. For the learned samplers, bars show the mean over three independent ES seeds, circles show the individual ES runs, and error bars denote one standard deviation across ES seeds.
        (b) Mean normalized return on Chain.
        (c) Total sampling probability assigned to the two Chain donor tasks.
        In (b--c), all curves are averaged over 100 held-out PPO seeds per sampler. Shaded regions denote 95\% bootstrap confidence intervals.
    }
    \label{fig:initial_exps}
\end{figure}

\vspace{-2mm}
\subsection{Capturing inter-task dynamics}
\label{sec: synthetic}

We first study whether DynATS can learn the dynamics between tasks in a controlled multi-task learning setting. We construct five-task sets in which each task's performance depends on the cumulative samples allocated to all tasks. The interaction matrix $W$ defines how samples allocated to task $i$ affect the performance of task $j$, allowing for both positive and negative transfer. We use ES to train DynATS with three different architectures on $256$ task sets and evaluate on $256$ unseen sets. We test a linear architecture, a non-linear MLP based architecture (DeepSets) and a transformer architecture (while ablating task and temporal attention). See Appendix \ref{app:task_dynamics} for the complete experiment details.

Performance is measured as the fraction of \emph{headroom} captured between uniform sampling and an oracle with access to the structure of the task set. Figure~\ref{fig:initial_exps} (a) compares the learned samplers with DRATS, the best-performing baseline. DRATS captures $26.2\%$ of the available headroom, while DynATS-Linear reaches $44.8\%$. DeepSets captures $53.6 \%$, while the Transformer captures $66.1\%$. The transformer architecture without temporal or task attention both capture approximately $60\%$, demonstrating the importance of both attention mechanisms. Unlike the oracle, the learned samplers must infer the tasks' dynamics online, which can partially explain the remaining gap. Nonetheless, this experiment demonstrates that DynATS captures the dynamics between tasks  (\textbf{\qref{Q:Q1}}). On RL benchmarks, the Transformer is better when tasks interact strongly; elsewhere, simpler learned samplers perform comparably, indicating that much of the gain comes from learning the sampler itself, see Appendix~\ref{app:arch_ablations}.

\vspace{-1.5mm}
\subsection{Multi-Task Sampler}
\label{sec:skillchain}

We construct a simple multi-task RL benchmark to show that we can learn a multi-task sampler that outperforms existing sampling strategies. \emph{Chain} contains two easier (\emph{donor}) tasks and two harder (\emph{recipient}) tasks with a simple curriculum: early interactions are most useful on the donors, while later interactions should move to the recipients. For more details, see Appendix \ref{app:multi_task}.

Figures~\ref{fig:initial_exps}(b--c) show that DynATS discovers this behavior.
It shifts from donors to recipients as training progresses, learning faster
than Uniform, DRATS, and a hand-designed curriculum that focuses on the
two donor tasks until they reach a return threshold of $0.9$, after which it
switches to the two recipients. DynATS achieves an AUC of $0.838$, compared
with $0.719$ for DRATS and $0.689$ for Uniform. It also outperforms the
hand-designed curriculum ($0.808$ AUC), primarily by shifting probability
mass from donors to recipients earlier than the curriculum does. The per-task
returns and sampling probabilities are shown in Appendix~\ref{app:chain_extra}. This experiment demonstrates that DynATS can
outperform sampling strategies that fix a prioritization rule a priori for a
given MTRL task set \textbf{(\qref{Q:Q2})}, by learning when the value of
sampling different tasks changes over the course of training.

\vspace{-2mm}
\subsection{Same-Domain Generalization}
\label{sec:in}

We next ask whether a sampler trained on a distribution over task sets can generalize zero-shot to unseen task sets from the same domain. We use two grid-based domains: the procedural GridWorld distribution from \cite{jackson2024discovering} and \cite{OPEN}, as well as a custom distribution of tasks generated from the XLand domain \citep{xland}. Even though these are RL benchmarks, we construct MTRL task sets by independently sampling $T$ tasks from the given distributions. We keep held-out test datasets of $32$ task sets with $T=5$ and $T=10$ tasks from both domains, where we evaluate the learned samplers \textit{without finetuning}, while the baselines are tuned for each task set. The full experimental details can be found in Appendix \ref{app:same_benchmark}.

Figure~\ref{fig:in_dist} shows that DynATS stays competitive with DRATS in the GridWorld domain, even though the margins between different sampling strategies are small. DynATS also transfers successfully to sets of $T=10$ tasks, despite only being trained on sets of $T=5$ tasks. For the XLand benchmark, DynATS outperforms all existing baselines, but there is a performance drop from $T=5$ to $T=10$ tasks. Nonetheless, this experiment proves three points: (i.) No sampling strategy that encodes a fixed prioritization rule is universally good: DRATS is the best sampling strategy in the GridWorld domain and close to uniform in XLand (see Appendix~\ref{app:drats_tuning}), which motivates DynATS; (ii.) DynATS can generalize to unseen task sets \textbf{(\qref{Q:Q3})} and (iii.) to larger task sets than those it was trained on.

\begin{figure}[t]
    \centering
    \includegraphics[width=\linewidth]{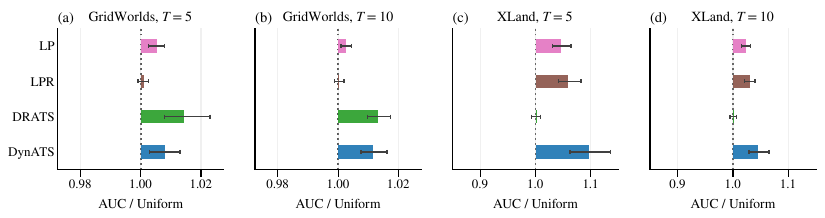}
    \caption{AUC of DynATS and baselines normalized against uniform sampling for $32$ held-out sets of $T=5$ and $T=10$ tasks from both the Gridworlds and the XLand benchmarks. All AUC results are obtained from the mean normalized returns over $100$ random PPO seeds.}
    \label{fig:in_dist}
\end{figure}

\begin{figure}[t]
    \centering
    \includegraphics[width=\linewidth]{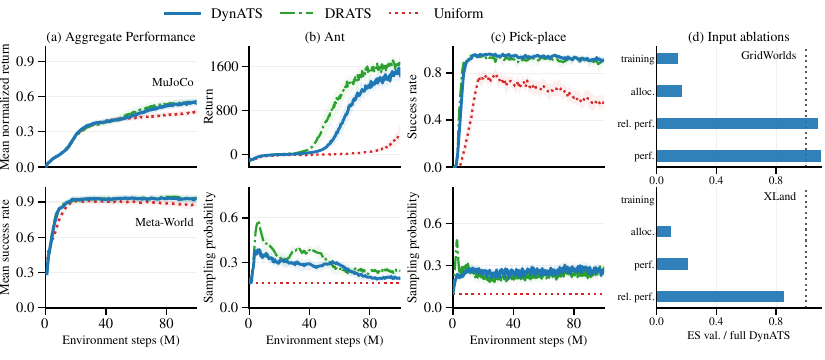}
    \caption{(a): Mean normalized return on all six Mujoco tasks and mean success rate on all ten Meta-World tasks over $10$ and $20$ seeds, respectively. (b): Individual returns and sampling probabilities on the Ant (Mujoco) task. (c): Individual returns and sampling probabilities on the Pick-place (Meta-World) task. (d): Ablations of the input features on the GridWorlds and XLand domains.}
    \label{fig:mujoco_main}
\end{figure}

\vspace{-2mm}
\subsection{Cross-Domain Generalization}
\label{sec:cross}

Finally, we test whether DynATS trained on one domain can transfer zero-shot to a substantially different one. We reuse DynATS trained on GridWorld with $T=5$ and deploy it directly on \emph{MuJoCo6} and \emph{Meta-World10} (results for Meta-World50 are also shown in Appendix~\ref{app:metaworld50_extra}). Mujoco6 contains $6$ tasks with different state and action-spaces. Meta-World10/50 contains $10/50$ robotic manipulation tasks with the same state and action-spaces. This represents a strong distribution shift, since the training domain consists of sets of $T=5$ maze-like environments with discrete actions. Despite this shift, DynATS receives the same task-learning features and \textit{requires no finetuning}. We follow as closely as possible the implementation details and hyperparameters specified by \cite{corrado2026distributionallyrobustmultitaskreinforcement} and compare DynATS only against uniform sampling and DRATS (since it was shown to be the best performing sampling strategy in \cite{corrado2026distributionallyrobustmultitaskreinforcement}). The full experimental details can be found in Appendix \ref{app:cross_benchmark}.

Figures~\ref{fig:mujoco_main} (a-c) show that DynATS substantially outperforms uniform sampling and remains competitive with DRATS, despite DRATS being tuned for the target sets. Interestingly, DynATS adopts a qualitatively similar strategy to DRATS, assigning more samples to the harder tasks, as can be seen for the Ant and Pick-Place tasks from Mujoco and Meta-World, respectively. Both methods improve aggregate performance largely through higher returns on these harder tasks relative to uniform sampling. This experiment demonstrates that: (i.) DynATS can generalize across domains since it's guided only by learning dynamics \textbf{(\qref{Q:Q4})}; (ii.) DynATS remains competitive with DRATS despite no finetuning. This is advantageous from a runtime viewpoint, as ES training on the GridWorld is substantially faster (roughly 1.3 hours on a H200 GPU) than the several Mujoco6 and MetaWorld10/50 runs DRATS requires to be optimized, see Appendix~\ref{app:training_time} for more details; (iii.) DynATS can be successfully deployed using running statistics to normalize the performance metrics, as can be seen from the Mujoco6 results, where no reference values were provided. We also deploy a linear DynATS sampler trained on GridWorlds. On Meta-World10, it performs on par with the Transformer sampler through the first $20$M environment steps, showing that a simpler learned sampler can also transfer to this benchmark (Appendix~\ref{app:mt10_linear}). Finally, we combine DynATS with PCGrad and MOORE, proving that DynATS can be seamlessly combined with MTRL-specific methods, improving their performance, see Appendix~\ref{app:mt10_extensions}.

\vspace{-2mm}
\subsection{Ablation of Input Features}
\label{sec:input_ablation}

We study which components of the sampler state are necessary for learning an effective sampling strategy. Starting from the full input set in Table~\ref{tab:sampler_inputs}, we train separate samplers using only: (i.) training proportion, (ii.) allocation features, (iii.) normalized performance features, or (iv.) relative performance features, and compare them with the full model. We repeat this ablation on GridWorld and XLand. For GridWorld, we report results over three ES seeds; for XLand, we use a single seed due to the substantially higher ES training cost, as is common in computationally intensive meta-learning and learned-optimization settings \citep{jackson2024discovering,OPEN}.

Results are shown in Figure~\ref{fig:mujoco_main} (d). Training proportion or allocation alone are insufficient on both domains, whereas performance features enable effective adaptive sampling. On GridWorld, either normalized or relative performance features alone are enough to learn a strong strategy, and can even outperform the full input set. On XLand, relative performance is more informative than normalized performance, while the best result is obtained with the complete feature set. This suggests that GridWorld admits simpler sampling rules, consistent with our observation that DynATS learns a DRATS-like strategy, whereas XLand benefits from combining absolute performance, cross-task comparisons, allocation history, and training progress. Overall, the ablation does not indicate that every feature is necessary in every domain, but that the full representation is the most robust choice across domains without assuming in advance which statistics will be informative.

\vspace{-2mm}
\subsection{Towards a General Learned Sampler}
\label{sec:distillation}

\begin{figure}[t]
    \centering
    \includegraphics[width=\linewidth]{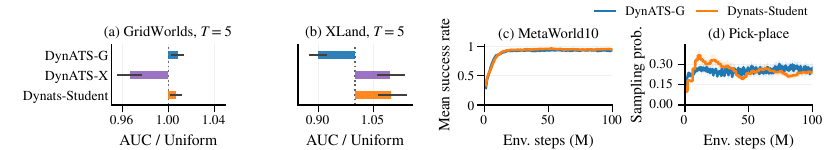}
    \caption{Cross-domain transfer of DynATS. DynATS-G and DynATS-X are the GridWorlds and XLand specialists, respectively, and DynATS-Student is the distilled sampler. Panels (a--b) report mean test AUC relative to Uniform on $32$ held-out sets of $T=5$ tasks per domain, with $100$ PPO seeds per set. Panels (c--d) compare DynATS-G and
    DynATS-Student on Meta-World10. Panel (c) shows the mean success rate
    across all ten tasks. Panel (d) shows the sampling probability used
    to collect rollouts on Pick-place. Both curves are averaged over $20$
    PPO seeds, with pointwise $95\%$ bootstrap confidence intervals.}
    \label{fig:distillation_transfer}
\end{figure}

The continuous-control experiments show that a DynATS sampler trained on GridWorlds can transfer to substantially different domains. To examine the limits of this transfer, we deploy the GridWorlds and XLand specialists, DynATS-G and DynATS-X, on each other's domains. Each specialist outperforms Uniform on its own domain, but both perform poorly on the other domain (Figure~\ref{fig:distillation_transfer}(a--b)).
This result is consistent with the different sampling priorities favored by both domains (Section~\ref{sec:in}).

These results motivate a single sampler that learns both strategies. We distill the two specialists into DynATS-Student, which learns to match the sampling distribution of the corresponding specialist during PPO training on each domain. The same student closely matches the in-domain specialists on both domains (Figure~\ref{fig:distillation_transfer}(a--b)). This demonstrates that one sampler can learn different (even opposing) strategies and when to deploy each by relying only on inter-task dynamics, without a domain identifier. We then deploy DynATS-Student zero-shot on Meta-World10. The student achieves a mean success rate comparable to DynATS-G over $100$M training steps (Figure~\ref{fig:distillation_transfer}(c)).
Figure~\ref{fig:distillation_transfer}(d) compares the sampling
probabilities assigned to Pick-place during training. These results demonstrate that the sampler can choose the appropriate strategy on domains it has not seen during training.

\vspace{-2mm}
\section{Discussion and Conclusion}

Existing adaptive task-sampling methods encode an a-priori assumption about what makes a task worth sampling, for example its performance gap, learning progress, or advantage magnitude. Our results show that the usefulness of these signals depends on the underlying task distribution, motivating DynATS: a method that learns a task-sampler that maps MTRL training signals directly to task-allocations. Across experiments, DynATS captures inter-task learning dynamics, discovers useful curricula, and generalizes zero-shot to previously unseen and/or larger task sets. Most notably, a sampler trained only
on GridWorld in just over an hour (see Appendix~\ref{app:training_time}) transfers directly to MuJoCo6 and Meta-World10/50 without any finetuning, remaining competitive with tuned DRATS. These results suggest that useful sampling strategies can be learned in inexpensive domains and reused on more complex domains.

\vspace{-2mm}
\paragraph{Limitations} Training DynATS with ES incurs a substantial one-off ES training cost. Deployment, however, is lightweight and requires only task-level statistics
already available during training and a forward pass through the frozen learned sampler. Our distillation experiment covers two source domains and one unseen target domain. Future work includes improving the stability of direct ES training on mixtures of domains, designing more diverse source task distributions, and evaluating shared samplers on a wider range of target domains.

\newpage
\subsection*{AI use statement}

In this work, we used generative AI tools to (i) assist in formulating and writing a proof of a mathematical claim, (ii) implement portions of our methods, and (iii) provide feedback on research experiments. We did not use generative AI tools for other applicable tasks requiring disclosure, including developing the main theoretical or conceptual framework, proposing or refining the central research hypotheses, generating synthetic datasets, or assisting with translation. The remaining required-disclosure tasks are not applicable to this work.

Additionally, we used generative AI tools to identify potentially relevant literature, generate and edit code for scientific plots, and improve the readability of text initially written by the authors. Generative AI tools were not used to draft sections of the paper.

For (i), LLMs assisted with a proof used to contextualize and motivate our work. This proof is not a main contribution and it was reviewed by several authors. For (ii), LLMs were used to accelerate experimentation by generating parts of the code. All AI-generated code was reviewed by an author. For (iii.), LLMs were used at times to provide simple feedback about research experiments.

All AI-rewritten text was reviewed and further modified by the authors. For literature research, all references suggested by LLMs were manually checked. Finally, the authors manually searched for relevant work that might have been missed by the LLMs.

We take responsibility for the final content of this work, including all text, claims, code, and other artifacts produced with the aid of generative AI.

\subsection*{Reproducibility statement}

We have taken steps to ensure that all experiments in this work are reproducible. Appendix~\ref{app:experiment_details} provides the relevant experimental details and Appendix~\ref{app:hyperparameters} the hyperparameters.


\bibliography{iclr2027_conference}
\bibliographystyle{iclr2027_conference}

\newpage
\appendix

\startcontents[appendices]
\printcontents[appendices]{l}{1}{\section*{\LARGE{Appendix}}\setcounter{tocdepth}{2}}

\newpage 

\section{Additional Theory}
\label{app:theory}

This section formalizes the toy contextual-bandit example used in
Section~\ref{sec:method}. The result is intentionally limited: it shows that a
single hand-specified interpretation of an observed learning signal may not
transfer across environments. It does not provide a regret guarantee for our
learned sampler or characterize the full MTRL optimization dynamics.

\subsection{Fixed Interpretations of a Learning Signal}
\label{app:fixed_rule}

\begin{proof}
Consider two tasks indexed by $A\in\{-1,+1\}$. At scheduling round $n$, the
sampler observes a signal $z_n\in\{-1,+1\}$. We compare two environments,
indexed by $\xi\in\{-1,+1\}$, with expected task utilities
\begin{equation}
    \mu_n^\xi(A)
    =
    \frac{1}{2}+\eta\xi z_n A,
    \qquad
    0<\eta<\frac{1}{2}.
    \label{eq:toy_utility}
\end{equation}
The argument holds conditional on any fixed sequence of observed signals
$z_1,\ldots,z_N$.

For $\xi=+1$, the optimal task is
\begin{equation}
    A_n^\star=z_n,
\end{equation}
whereas for $\xi=-1$ it is
\begin{equation}
    A_n^\star=-z_n.
\end{equation}
In either environment, choosing the suboptimal task incurs utility loss
$2\eta$.

Let $q(\cdot\mid z)$ be any fixed, possibly stochastic, mapping from the
observed signal to a distribution over the two tasks. Define its expected
instantaneous regret in environment $\xi$ as
\begin{equation}
    r_n^\xi(q)
    =
    \mu_n^\xi(A_n^\star)
    -
    \mathbb{E}_{A\sim q(\cdot\mid z_n)}
    \left[
        \mu_n^\xi(A)
    \right],
    \label{eq:instantaneous_regret}
\end{equation}
and its cumulative regret as
\begin{equation}
    R_N^\xi(q)
    =
    \sum_{n=1}^N r_n^\xi(q).
    \label{eq:cumulative_regret}
\end{equation}

Write
\begin{equation}
    p_n
    =
    q(A=z_n\mid z_n)
\end{equation}
for the probability that the rule follows the observed signal. In the
$\xi=+1$ environment, following the signal is optimal, and hence
\begin{equation}
    r_n^+(q)
    =
    2\eta(1-p_n).
\end{equation}
In the $\xi=-1$ environment, reversing the signal is optimal, giving
\begin{equation}
    r_n^-(q)
    =
    2\eta p_n.
\end{equation}
Therefore,
\begin{equation}
    r_n^+(q)+r_n^-(q)
    =
    2\eta
\end{equation}
at every round. Summing over $N$ scheduling decisions yields
\begin{equation}
    R_N^+(q)+R_N^-(q)
    =
    2\eta N.
\end{equation}
At least one of these two nonnegative regrets must therefore be at least half
their sum:
\begin{equation}
    \max_{\xi\in\{-1,+1\}}
    R_N^\xi(q)
    \geq
    \eta N.
\end{equation}
This proves Proposition~\ref{prop:fixed_rule}.
\end{proof}

The result is a minimal no-universal interpretation statement. It does not
claim that a learned sampler supplied with the same single signal necessarily
avoids this lower bound. Rather, it shows that a hand-specified relationship
between one observed learning statistic and task priority can be systematically
wrong when the meaning of that statistic differs across environments. Our
sampler instead receives multiple task-state features and learns during
training how they should be combined. Whether this learned mapping
captures useful structure is established empirically.

\newpage
\section{DynATS Details}
\label{app:method}

\subsection{Input Features}
\label{app:input_features}

For each task $i$ at sampler epoch $n$, DynATS receives the seven
task-level features summarized in Table \ref{tab:sampler_inputs}. Let $\hat J_{n,i}$ denote
the current performance estimate, and let $J_i^{\min}$ and
$J_i^{\mathrm{ref}}$ denote lower and upper reference values. We define
the performance range
\begin{equation}
    \Delta_i = J_i^{\mathrm{ref}} - J_i^{\min}.
\end{equation}

For any task-level quantity $a_i$, we denote standardization across the
$T$ tasks by
\begin{equation}
    z(a_i)
    =
    \frac{
        a_i - \frac{1}{T}\sum_{j=1}^{T} a_j
    }{
        \operatorname{std}(a_1,\ldots,a_T) + \epsilon
    },
\end{equation}
where $\epsilon$ is a small constant for numerical stability.

\paragraph{Relative Allocation.}
Let $q_{n,i}$ be the probability of sampling task $i$. We express this
probability relative to uniform sampling:
\begin{equation}
    x^{\mathrm{alloc}}_{n,i}
    =
    \log(Tq_{n,i}).
\end{equation}
Thus, $x^{\mathrm{alloc}}_{n,i}=0$ corresponds to uniform sampling,
while positive and negative values indicate over- and under-sampling,
respectively.

\paragraph{Relative Cumulative Allocation.}
Let $a_{n,i}$ denote the fraction of the rollout budget actually
allocated to task $i$ at epoch $n$. We define
\begin{equation}
    x^{\mathrm{cum}}_{n,i}
    =
    \frac{T}{n}\sum_{k=1}^{n} a_{k,i}.
\end{equation}
A value of one means that task $i$ has received exactly the same budget up to epoch $n$ as would be allocated via uniform sampling.

\paragraph{Performance.}
We normalize task performance to a common scale:
\begin{equation}
    x^{\mathrm{perf}}_{n,i}
    =
    \operatorname{clip}
    \left(
        \frac{\hat J_{n,i} - J_i^{\min}}{\Delta_i},
        0,1
    \right).
\end{equation}

\paragraph{Performance Change.}
The normalized change in performance since the previous sampler epoch is
\begin{equation}
    x^{\Delta\mathrm{perf}}_{n,i}
    =
    \operatorname{clip}
    \left(
        \frac{\hat J_{n,i} - \hat J_{n-1,i}}{\Delta_i},
        -1,1
    \right).
\end{equation}
This feature is set to zero at the first epoch.

\paragraph{Relative Performance.}
To describe how a task is performing relative to the other tasks in
the current set, we standardize normalized performance across tasks:
\begin{equation}
    x^{\mathrm{rel\text{-}perf}}_{n,i}
    =
    z\!\left(x^{\mathrm{perf}}_{n,i}\right).
\end{equation}

\paragraph{Relative Performance Change.}
Similarly, we standardize performance change across tasks:
\begin{equation}
    x^{\mathrm{rel\text{-}\Delta perf}}_{n,i}
    =
    z\!\left(x^{\Delta\mathrm{perf}}_{n,i}\right).
\end{equation}

\paragraph{Training Proportion.}
Finally, every task receives the fraction of the training horizon that
has elapsed:
\begin{equation}
    x^{\mathrm{train}}_{n,i}
    =
    \frac{n-1}{N-1},
\end{equation}
where $N$ is the total number of PPO epochs.

When a task is not sampled during an epoch, its most recent performance
estimate is carried forward. When fixed reference values
$J_i^{\min}$ and $J_i^{\mathrm{ref}}$ are unavailable, they are replaced
by running task-level estimates as described in Section \ref{sec:method}.

\subsection{ES-Training Algorithm}
\label{app:es-training}

\begin{algorithm}[H]
\caption{ES training of the task-sampler with antithetic sampling}
\label{alg:es_sampler}
\begin{algorithmic}[1]
\REQUIRE Task-suite distribution \(\mathcal{D}\), population size \(P\), generations \(G\), noise scale \(\sigma\)
\STATE Initialize sampler center \(\phi\)
\FOR{\(g=1,\ldots,G\)}
    \FOR{\(j=1,\ldots,P/2\) \textbf{ in parallel}}
        \STATE Sample \(\epsilon_j\sim\mathcal{N}(0,I)\)
        \STATE Sample task suite \(\mathcal{E}_j\sim\mathcal{D}\) and PPO seed \(\xi_j\)
        \STATE \(\phi_j^+ \gets \phi+\sigma\epsilon_j\), \(\phi_j^- \gets \phi-\sigma\epsilon_j\)
        \STATE \(F_j^+ \gets \textsc{MTRL-AUC}(\phi_j^+;\mathcal{E}_j,\xi_j)\)
        \STATE \(F_j^- \gets \textsc{MTRL-AUC}(\phi_j^-;\mathcal{E}_j,\xi_j)\)
        \STATE \(s_j \gets \operatorname{sign}(F_j^+-F_j^-)\)
    \ENDFOR
    \STATE \(\widehat{\nabla_\phi F}
    \gets
    \frac{1}{P\sigma}
    \sum_{j=1}^{P/2}
    s_j\epsilon_j\)
    \STATE Update \(\phi\) with Adam using \(\widehat{\nabla_\phi F}\)
    \STATE Periodically evaluate and checkpoint \(\phi\) on held-out validation runs
\ENDFOR
\RETURN Best Validation Center \(\phi\)
\end{algorithmic}
\end{algorithm}

\subsection{Transformer Architecture}
\label{app:transformer_arch}

\begin{figure}[H]
    \centering
    \includegraphics[width=0.75\linewidth]{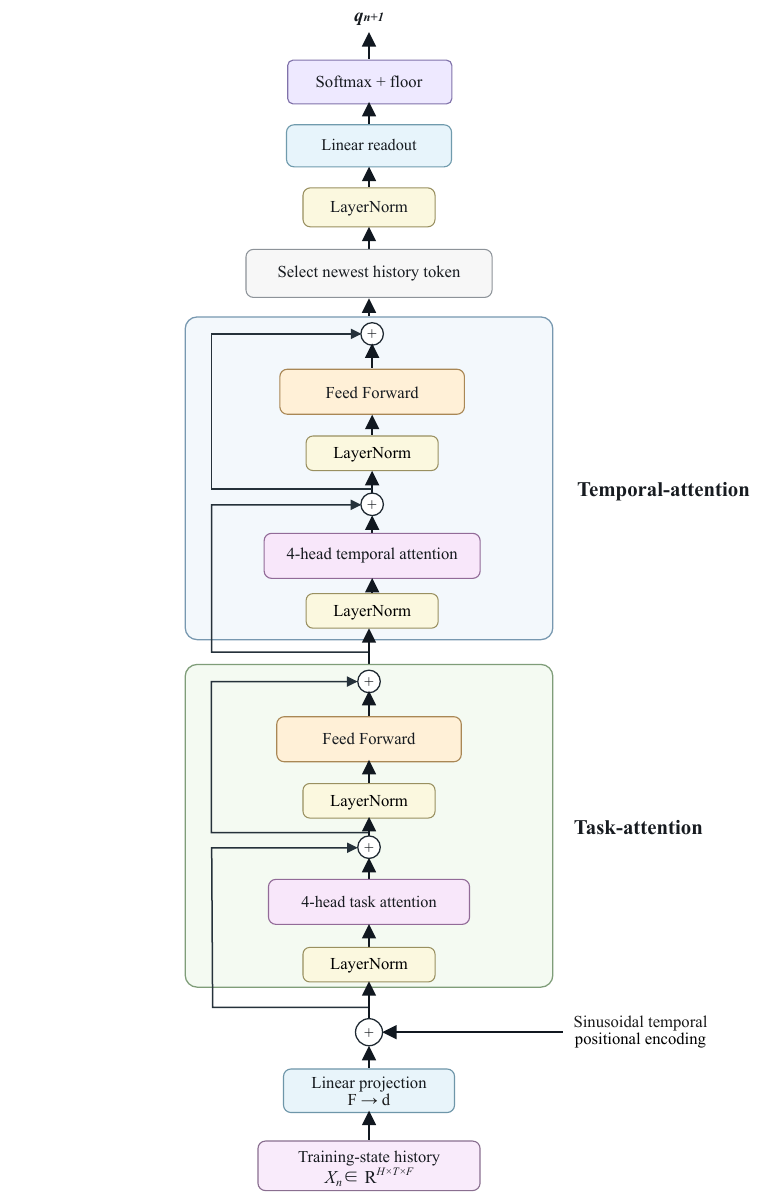}
    \caption{\textbf{DynATS Transformer architecture.}
    The training-state history is projected to a shared latent representation.
    Task attention first models interactions between tasks at each history position,
    followed by temporal attention over the history of each task. The most recent
    representation of each task is mapped to a sampling logit, and a softmax with
    a minimum-probability floor produces the next sampling distribution
    $q_{n+1}$.}
    \label{fig:transformer_arch}
\end{figure}

DynATS uses a small Transformer architecture with roughly four thousand parameters that jointly models relationships between tasks and
their evolution over training. Figure~\ref{fig:transformer_arch} summarizes the
architecture. At sampling step $n$, the input is a history of task-level features
\[
    X_n \in \mathbb{R}^{H \times T \times F},
\]
where $H$ is the history length, $T$ is the number of tasks, and $F$ is the number
of input features per task. Each feature vector is first projected independently
into a $d$-dimensional embedding,
\[
    e_{h,i} = W_{\mathrm{in}} x_{h,i} + b_{\mathrm{in}} + p_h,
\]
where $p_h$ is a fixed sinusoidal positional encoding for temporal position $h$.

The projected representations are processed by two Transformer blocks. First,
\emph{task attention} is applied independently at every history position. For each
$h$, the $T$ task representations attend to one another through four-head
self-attention. This allows the representation of task $i$ to depend on the state
of the other tasks in the current task set.

The resulting representations are then processed by \emph{temporal attention}.
For each task independently, four-head self-attention is applied across its $H$
history positions. This allows the sampler to condition its decision not only on
the current task statistics, but also on how those statistics have evolved during
training. The temporal block has the same layer-normalization, residual, and
feed-forward structure as the task-attention block.

After temporal attention, we retain only the representation corresponding to the
most recent history position for each task. A final layer normalization and shared
linear readout produce one scalar logit $u_{n,i}$ per task. These logits are
converted to sampling probabilities using
\[
    \tilde q_{n+1,i}
    =
    \frac{\exp(u_{n,i})}
         {\sum_{j=1}^{T}\exp(u_{n,j})},
    \qquad
    q_{n+1,i}
    =
    m + (1-Tm)\tilde q_{n+1,i},
\]
where $m<1/T$ is the minimum sampling probability.

Importantly, no task identities or task positional embeddings are provided.
Parameters are shared across tasks and task attention is permutation equivariant:
permuting the ordering of tasks therefore produces the same permutation of the
output sampling probabilities. In contrast, temporal positional encodings are
included because the ordering of observations within the training history is
meaningful. This separation allows the same sampler to operate on previously
unseen task sets and on different numbers of tasks.

\newpage
\section{Additional Experimental Results}
\label{app:additional_results}

\subsection{Chain}
\label{app:chain_extra}

\begin{figure}[t]
    \centering
    \includegraphics[width=\linewidth]{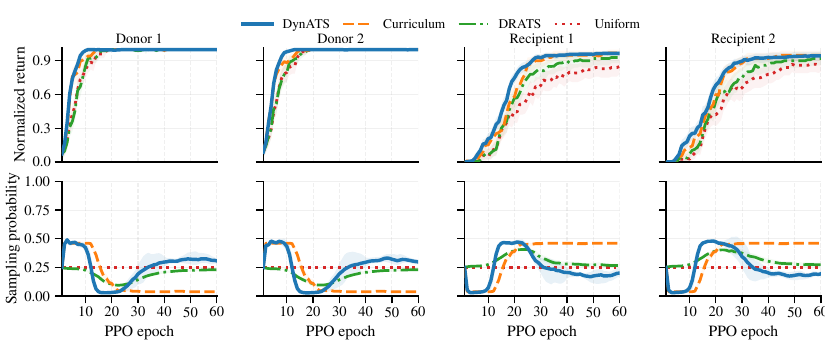}
    \caption{Per-task returns and sampling probabilities for the Chain benchmark. Curves represent the mean over $100$ independent seeds with $95$ percentage confidence interval.}
    \label{fig:chain_grid}
\end{figure}

Figure~\ref{fig:chain_grid} shows the per-task returns and sampling probabilities on all Chain tasks for DynATS, the hand-designed curriculum, DRATS and uniform sampling.

\subsection{ES Meta-Training Curves}

\begin{figure}
    \centering
    \includegraphics[width=\linewidth]{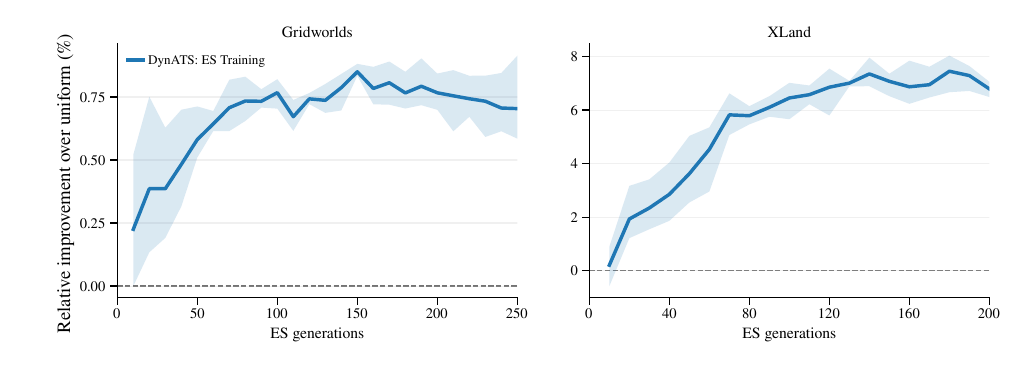}
    \caption{Relative AUC improvement of DynATS over uniform sampling during ES meta-training. Every $10$ generations, the ES center is evaluated on $32$ unseen task sets. Curves show the mean across $3$ seeds, with $95\%$ confidence intervals.}
    \label{fig:es_stability}
\end{figure}

Figure \ref{fig:es_stability} shows the training curves of DynATS' ES-based meta-training on the GridWorlds and XLand domains averaged over $3$ independent seeds, showing that ES meta-training is stable. While there is some statistical variance between seeds, all consistently improve throughout training and converge to similar performance values on both domains.

\subsection{Architectural Ablations}
\label{app:arch_ablations}

\begin{figure}
    \centering
    \includegraphics[width=\linewidth]{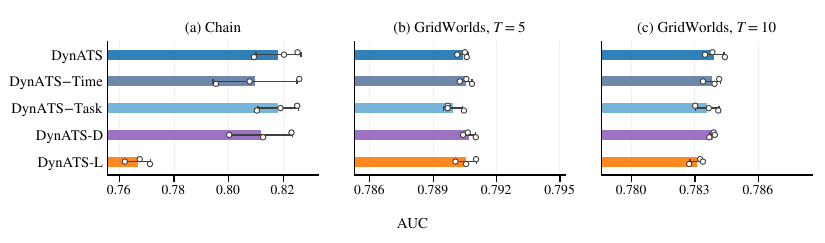}
    \caption{Test AUC of normalized returns for DynATS architectures on
(a) Chain, (b) GridWorlds with $T=5$, and (c) GridWorlds with $T=10$.
DynATS-L, DynATS-D, and DynATS use linear, DeepSets, and full Transformer
backbones, respectively. DynATS-Task and DynATS-Time remove task and
temporal attention, respectively. Each dot represents one of three
independent ES training runs. For each run, AUC is averaged over 100
held-out PPO seeds on Chain and over 32 held-out task sets with 100
PPO seeds per set at each GridWorlds task count. Bars show the mean
across ES runs.}
    \label{fig:arch_ablation}
\end{figure}

We compare the Linear, DeepSets, and Transformer backbones for DynATS on Chain and GridWorlds. We also ablate the Transformer's task and temporal attention mechanisms one at a time. Figure~\ref{fig:arch_ablation} reports AUC. On Chain, the Linear model has the lowest mean AUC among the three backbones, followed by DeepSets and the full Transformer.
Removing temporal attention reduces mean AUC, and removing task attention has little effect. On GridWorlds, the architectures perform similarly at both $T=5$ and $T=10$, with the Linear model obtaining the lowest mean AUC at $T=10$ by a small margin.  On XLand (single ES seed per architecture, using $16$ of the $32$ test sets, $100$ PPO seeds each), the three backbones (Linear, DeepSets and Transformer) perform similarly. All three outperform uniform sampling and DRATS by approximately $0.015$--$0.02$ AUC.

All learned samplers receive the same input features and are permutation-equivariant functions of the full task set: the relative performance features are $z$-scores across tasks (Appendix~\ref{app:input_features}), and every architecture mixes information across tasks, via mean pooling $\frac{1}{T}\sum_{j}h_j$ in the Linear and DeepSets samplers (Appendix~\ref{app:task_dynamics}) and via task attention in the Transformer, which generalizes mean pooling to input-dependent weights. They therefore differ not in whether they model inter-task interactions, but in how (and how strongly) they do it: linearly (Linear), nonlinearly (DeepSets), or via attention across tasks and time (Transformer).

Together with the synthetic results in Section~\ref{sec: synthetic}, these results show that the transformer architecture is not strictly necessary on all benchmarks (in some, a simpler linear architecture suffices), but the transformer architecture is always either the best or on-par with the best performers on all benchmarks. In benchmarks where inter-task interactions are present by design (Synthetic and Chain), the complete transformer architecture outperforms all others. We therefore consider the transformer architecture to be the most adequate one for task sampling in MTRL. We also note that the runtime/resources bottleneck, in both training and deployment, is in the environment interactions and PPO updates (see Table \ref{tab:deployment_compute}), rather than the sampler's architecture, thus justifying using the transformer.

\subsection{DRATS Tuning}
\label{app:drats_tuning}

\begin{figure}[t]
    \centering
    \includegraphics[width=\linewidth]{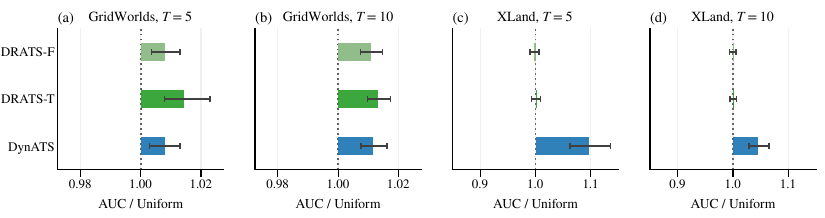}
    \caption{Validation-fixed DRATS (DRATS-F), per-test-task-set tuned
    DRATS (DRATS-T), and in-domain DynATS on GridWorlds and XLand.
    Bars show mean test AUC divided by mean Uniform AUC.}
    \label{fig:drats_fixed_vs_tuned}
\end{figure}

We compare two ways of selecting the DRATS hyperparameter $\eta$ using  $\alpha=\eta/2$. DRATS-F selects one $\eta$ on validation task sets for each domain and task count, then reuses it on all corresponding test sets. DRATS-T
selects $\eta$ separately on each test task set by maximizing mean AUC
across its PPO seeds. Figure~\ref{fig:drats_fixed_vs_tuned} shows that
per-set tuning yields a small gain over DRATS-F on GridWorlds, where both
variants perform close to DynATS. On XLand, both DRATS variants perform
close to Uniform, while DynATS achieves higher mean AUC at both task
counts.

\begin{figure}[t]
    \centering
    \includegraphics[width=\linewidth]{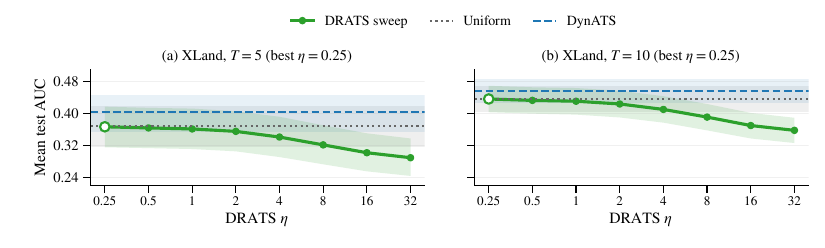}
    \caption{DRATS sensitivity to $\eta$ on held-out XLand task sets. Each point shows mean AUC across test task sets and PPO seeds for a single shared $\eta$. Shaded regions show pointwise $95\%$ bootstrap
    confidence intervals across task sets and PPO seeds. Dotted and
    dashed lines show the mean AUC of Uniform and DynATS, respectively.}
    \label{fig:xland_drats_eta_sweep}
\end{figure}

To examine the effect of $\eta$ on XLand, Figure~\ref{fig:xland_drats_eta_sweep} reports mean test AUC when each hyperparameter value is used across all test task sets. For both $T=5$ and $T=10$, DRATS achieves its highest mean AUC at $\eta=0.25$, the smallest value tested, and performs close to Uniform at this setting. With $\alpha=\eta/2$, increasing $\eta$ gives more weight to the performance-gap signal, making DRATS prioritize harder tasks more strongly. Mean AUC
declines as $\eta$ increases in both settings, suggesting that DRATS is most effective on XLand when its sampling rule stays closer to Uniform. This points towards a mismatch between the prioritization rule that DRATS assumes and the XLand benchmark, which further motivates the need of learned samplers.

\begin{figure}[h]
\centering
\includegraphics[width=0.6\linewidth]{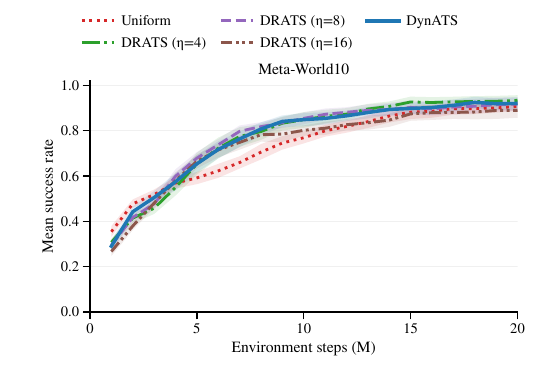}
\caption{Mean success rate on Meta-World10 for uniform sampling, DRATS with $\eta\in\{4, 8, 16\}$ ($\eta=4$ selected on GridWorlds validation sets), and DynATS (trained on GridWorlds). Shaded regions show $95\%$ bootstrap confidence intervals over $20$ PPO seeds.}
\label{fig:mt10_drats_transfer}
\end{figure}

\paragraph{Transferring DRATS.} We deploy DRATS on Meta-World10 with $\eta=4$ ($\alpha=2$), selected on GridWorlds validation task sets without any target-domain information (DRATS-F), and additionally with a more aggressive $\eta=16$ ($\alpha=8$). Figure~\ref{fig:mt10_drats_transfer} compares them with DRATS using $\eta=8$, the value used by \citet{corrado2026distributionallyrobustmultitaskreinforcement} on Meta-World10, and with DynATS. DRATS-F performs comparably to both (AUC of $0.774$ vs.\ $0.775$ and $0.772$), while $\eta=16$ performs worse ($0.741$). Hence, reusing a simple rule can suffice when its strategy suits the target benchmark, although it remains sensitive to $\eta$. This does not hold in general: DRATS is significantly outperformed by DynATS on XLand and Chain, and is significantly less sample efficient than DynATS when combined with MOORE (Appendix~\ref{app:mt10_extensions}). Moreover, the $\eta$ selected by per-set tuning varies strongly across GridWorlds task sets of the same distribution (from $0.25$ to $32$), whereas DynATS requires no tuning.

\subsection{MuJoCo6}
\label{app:mujoco6_extra}

\begin{figure}[H]
    \centering
    \includegraphics[width=\linewidth]{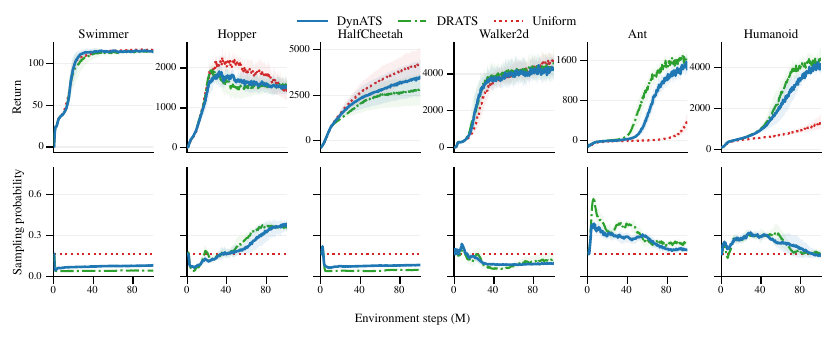}
    \caption{Per-task returns and sampling probabilities for the MuJoCo6 benchmark. Curves represent the mean over $10$ independent seeds with $95$ percentage confidence interval.}
    \label{fig:mujoco6_grid}
\end{figure}

Figure~\ref{fig:mujoco6_grid} shows the per-task returns and sampling probabilities on all MuJoCo6 tasks for DynATS (trained on the GridWorld distribution), DRATS and Uniform Sampling. As stated in Section~\ref{sec:cross}, DynATS learned a similar strategy to DRATS, with both methods assigning extremely similar sampling probabilities to all tasks throughout training. We remind the reader that DynATS is deployed \textit{without finetuning}, while DRATS has been finetuned for this specific benchmark by \cite{corrado2026distributionallyrobustmultitaskreinforcement} by searching over the temperature of the softmax.

\subsection{MetaWorld10}
\label{app:metaworld10_extra}

\begin{figure}[h]
    \centering
    \includegraphics[width=\linewidth]{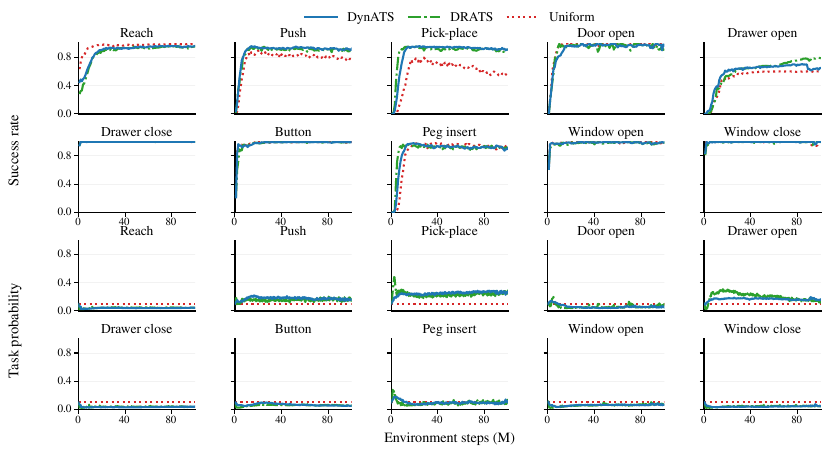}
    \caption{Per-task success rates and sampling probabilities for the Meta-World 10 benchmark. Curves represent the mean over $20$ independent seeds}
    \label{fig:metaworld10_grid}
\end{figure}

Figure~\ref{fig:metaworld10_grid} shows the per-task success rates and sampling probabilities on all Meta-World 10 tasks for DynATS (trained on the GridWorld distribution), DRATS and Uniform Sampling. The outcomes are extremely similar to the ones from the MuJoCo6 experiment, see Appendix~\ref{app:mujoco6_extra}. DynATS and DRATS are indistinguishable, sampling the harder tasks (e.g. Pick-place) more often.

\subsubsection{Transfer with a Linear Sampler}
\label{app:mt10_linear}

\begin{figure}[t]
    \centering
    \includegraphics[width=\linewidth]{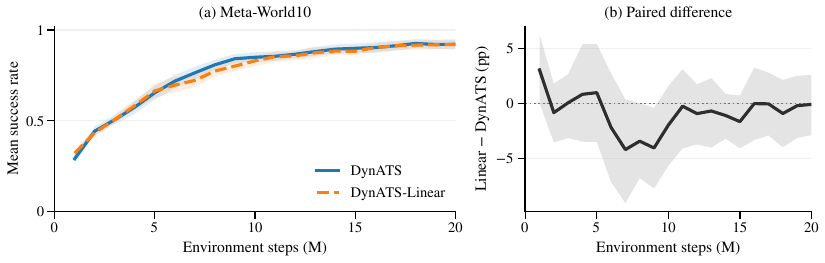}
    \caption{Zero-shot transfer of DynATS and DynATS-Linear to
    Meta-World10. (a) Success rate averaged over the ten tasks and
    PPO seeds. (b) Mean success-rate difference between DynATS-Linear
    and DynATS, in percentage points. Shading shows pointwise $95\%$
    bootstrap confidence intervals over PPO seeds, with paired
    resampling in panel (b).}
    \label{fig:mt10_linear}
\end{figure}

We compare the full-history linear sampler (DynATS-Linear) with the
Transformer sampler used in the main experiments (DynATS). Both
samplers are trained on five-task GridWorlds sets and remain frozen
during PPO training on Meta-World10. We compare the first $20$M
environment steps per PPO seed. Figure~\ref{fig:mt10_linear} shows that the two samplers perform similarly. The comparable learning curves indicate that the linear sampler can recover a sampling strategy that transfers effectively from GridWorlds to Meta-World10.

\subsubsection{Sensitivity to Return References}
\label{app:mt10_reference_sensitivity}

\begin{figure}[t]
    \centering
    \includegraphics[width=0.85\linewidth]{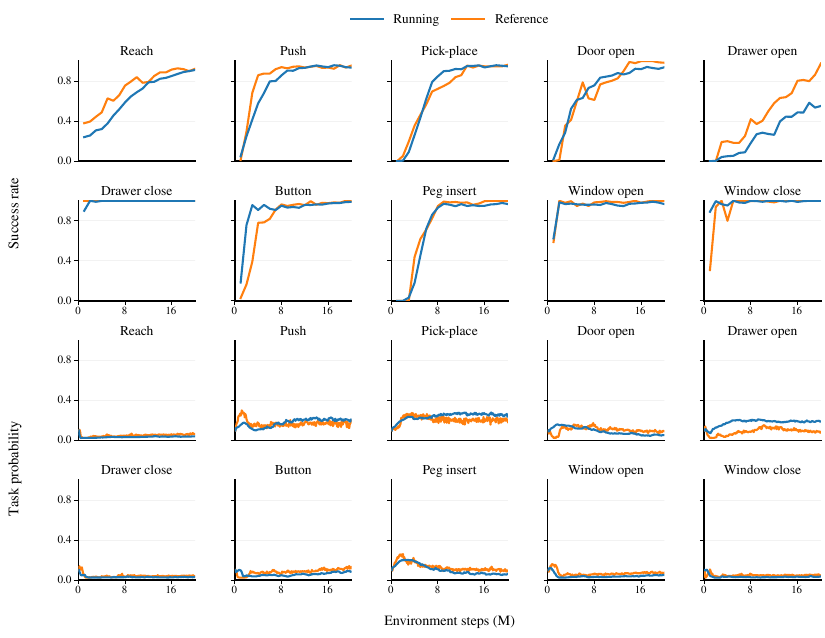}
    \caption{Meta-World10 success rates and sampling probabilities for all ten tasks using reference performance values and running statistics . Curves average over five PPO seeds. }
    \label{fig:mt10_reference_sensitivity}
\end{figure}

We compare the default return references (Reference) described in
Appendix~\ref{app:cross_benchmark} with an alternative approach that uses the
minimum and maximum PPO episode returns observed so far for each task and no random policy episodes (Running). We deploy the same DynATS
sampler (trained on GridWorlds) in both conditions and compare five PPO seeds
through $20$M training steps. Figure~\ref{fig:mt10_reference_sensitivity}
reports success rates and sampling probabilities for all ten tasks. In general, we note that the performance of the alternative that uses running statistics is worse on the Drawer-Open, while performance on all remaining tasks is quite similar. Differences could also be explained by the small amount of seeds ($5$). Nonetheless, the sampling behavior of both approaches is quite similar. These results, alongside those of MuJoCo6, show that DynATS can be deployed with estimated references; Appendix~\ref{app:reference_perturbation} shows that it is robust to moderate reference errors, and no more sensitive than DRATS to large ones.

\subsubsection{Combining DynATS with MTRL Methods}
\label{app:mt10_extensions}

We evaluate whether DynATS (and DRATS) can be combined with MTRL-specific methods: MOORE \citep{hendawy2024multitask} and PCGrad \citep{gradient_surgery}. MOORE uses task-conditioned mixtures of orthogonal experts in the actor and critic networks, while PCGrad projects conflicting task gradients before updating the actor and critic. In short, the former is a specialized MTRL architecture, while the latter mitigates task interference.

\begin{figure}[t]
    \centering
    \includegraphics[width=0.85\linewidth]{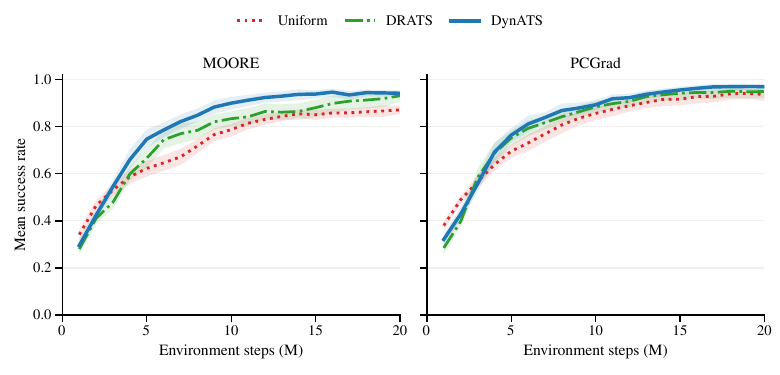}
    \caption{Mean success rate on Meta-World10 when combining MOORE (left) and PCGrad (right) with uniform sampling, DRATS, and DynATS. Shaded regions show $95\%$ bootstrap confidence intervals over $20$ PPO seeds.}
    \label{fig:mt10_extensions}
\end{figure}

Figure~\ref{fig:mt10_extensions} compares how both of these MTRL-specific methods perform when combined with uniform sampling, DRATS, and DynATS (trained on the Gridworlds domain). Both methods benefit from adaptive task sampling. With PCGrad, DynATS and DRATS perform similarly. With MOORE, DynATS is significantly more sample efficient than DRATS (AUC of $0.814$ vs.\ $0.764$). Thus, a fixed rule tuned for one learner need not transfer to another, whereas DynATS adapts to the observed learning dynamics.

\subsection{MetaWorld50}
\label{app:metaworld50_extra}

\begin{figure}[H]
    \centering
    \includegraphics[width=0.95\linewidth]{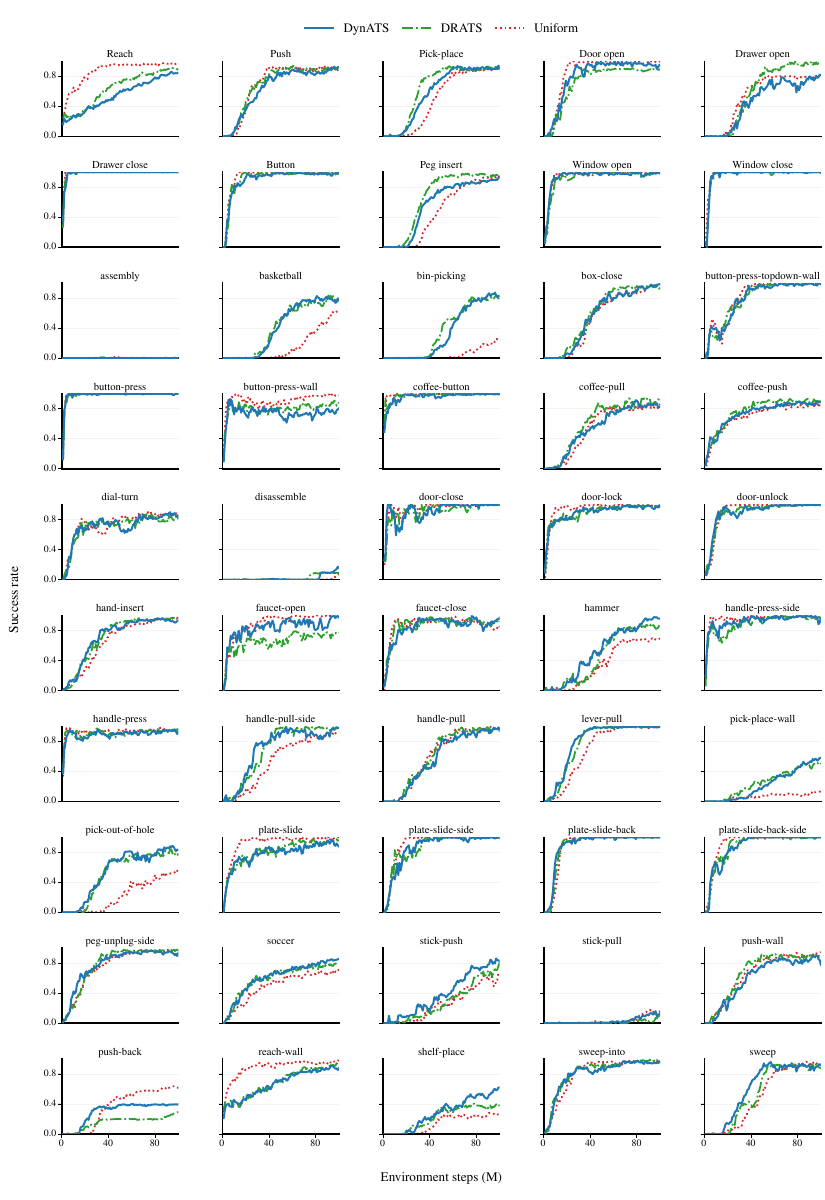}
    \caption{Per-task success rates for the Meta-World 50 benchmark. Curves represent the mean over $10$ independent seeds}
    \label{fig:metaworld50_success}
\end{figure}

\begin{figure}[H]
    \centering
    \includegraphics[width=0.95\linewidth]{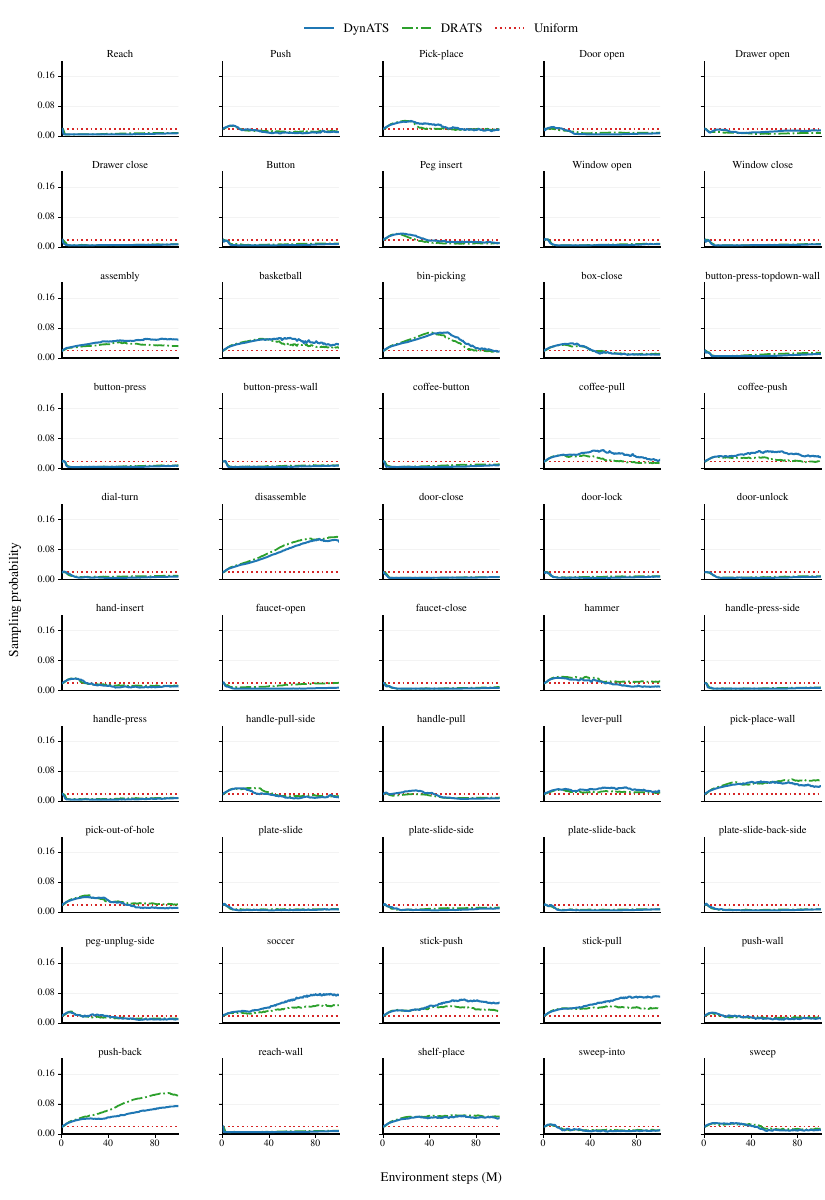}
    \caption{Per-task sampling probabilities for the Meta-World 50 benchmark. Curves represent the mean over $10$ independent seeds}
    \label{fig:metaworld50_sampling}
\end{figure}

Figures~\ref{fig:metaworld50_success} and \ref{fig:metaworld50_sampling} show the per-task success rates and sampling probabilities on all Meta-World 50 tasks for DynATS (trained on the GridWorld distribution), DRATS and Uniform Sampling. Once again, the outcomes are similar to the ones from the MuJoCo6 and Meta-World 10 experiments, see Appendix~\ref{app:mujoco6_extra} and~\ref{app:metaworld10_extra}. DynATS and DRATS demonstrate similar sampling strategies, but here the differences are more noticeable. The general strategy of sampling the harder tasks more often is still present in both methods and they over-sample and under-sample the same tasks. However, there is a larger relative difference in the sampling probabilities assigned to the tasks. For example, DRATS samples experiences from push-back consistently more often than DynATS. Curiously, however, DRATS is the worst performing method on that particular task and uniform sampling is even the best method, despite sampling it the least out of the three methods. This demonstrates that, in MTRL, due to complex cross-task dynamics throughout training, sampling a particular task more often does not necessarily correlate with a better performance on said task.

\begin{figure}[h]
    \centering
    \includegraphics[width=0.60\linewidth]{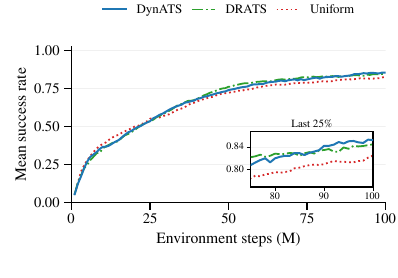}
    \caption{Mean success rate over the $50$ Meta-World 50 tasks. The inset zooms in on the final $25\%$ environment steps. All curves are obtained by calculating the mean over $10$ seeds.}
    \label{fig:metaworld50_aggregate}
\end{figure}

Figure~\ref{fig:metaworld50_aggregate} shows the mean success rate on all Meta-World 50 tasks. DynATS and DRATS outperform uniform sampling, achieving a success rate after $100M$ environment steps roughly $3\%$ higher.

\subsection{Worst-Task Performance}

\begin{figure}[h]
    \centering
    \includegraphics[width=\linewidth]{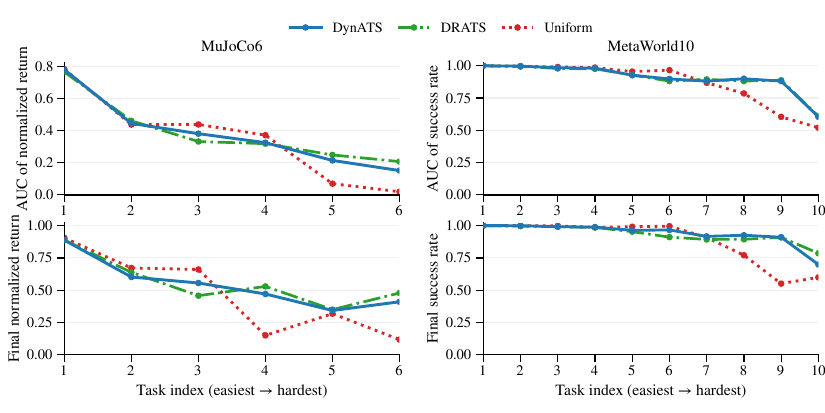}
    \caption{AUC of performance (top row) and final performance (bottom row) for all Mujoco6 and Meta-World10 tasks, averaged over $10$ and $20$ seeds, respectively.}
    \label{fig:worst_task_performance}
\end{figure}

Figure~\ref{fig:worst_task_performance} shows the AUC of performance (top row) and final performance (bottom row) for all MuJoCo6 and Meta-World10 tasks. For MuJoCo6, performance is measured as the mean normalized return, and for Meta-World10 as the mean success rate. In both benchmarks, DRATS and DynATS sacrifice a small amount of performance on the easier tasks to achieve a higher performance on the harder tasks, similar to the findings of \cite{corrado2026distributionallyrobustmultitaskreinforcement}.

\subsection{DynATS training and deployment: computational effort}
\label{app:training_time}

\subsubsection{ES training}

Training DynATS is considerably more expensive than deploying it. During
training, ES evaluates each candidate sampler through a complete MTRL
training run, resulting in a large number of environment interactions.
However, the ES population and inner MTPPO runs are vectorized, such that many candidate samplers are evaluated in parallel on a single GPU.

Table~\ref{tab:dynats_compute} reports the computational cost of representative end-to-end ES runs for the GridWorld and XLand domains. We report the complete wall-clock time, including compilation
and validation, together with the number of environment transitions consumed by ES training and checkpoint validation. All training hyperparameters are reported in
Appendix~\ref{app:hyperparameters}.

\begin{table}[h]
    \centering
    \small
    \caption{Computational effort of DynATS ES training runs. Environment interactions include all candidate MTPPO runs executed during ES training; validation interactions correspond to periodic evaluation of
    the ES center on held-out task sets. These experiments were performed on an Nvidia H200 GPU.}
    \label{tab:dynats_compute}
    \begin{tabular}{lcc}
        \toprule
        & GridWorld & XLand \\
        \midrule
        ES generations
            & 250 & 200 \\
        ES population
            & 512 & 256 \\
        Training interactions
            & $19.20$B & $51.20$B \\
        Validation interactions
            & $6.24$B & $13.44$B \\
        Total interactions
            & $25.44$B & $64.64$B \\
        Wall-clock time
            & $1.30$ h & $11.54$ h \\
        \bottomrule
    \end{tabular}
\end{table}

For comparison, DRATS-T (Appendix~\ref{app:drats_tuning}) tunes $\eta$ separately for every test task set, sweeping $8$ values with $100$ PPO seeds each. This requires $120$M ($T=5$) and $240$M ($T=10$) environment interactions per GridWorld task set, and $0.8$B and $1.6$B per XLand task set, i.e., $11.5$B and $76.8$B in total over the $64$ test sets. A complete DynATS ES run requires $25.44$B (GridWorld) and $64.64$B (XLand) interactions. However, this cost is incurred once, whereas DRATS must be retuned for every new task set, and the trained sampler can additionally be reused on other domains (Section~\ref{sec:cross}).

Despite using fewer candidate evaluations, XLand is substantially more
expensive because each candidate requires a longer and more computationally
demanding MTPPO run. Accordingly, the representative XLand ES run takes
approximately $11.5$ hours, compared with $1.3$ hours for GridWorld.

These measurements correspond to the complete configured training procedure, including all ES generations and periodic evaluations of the ES center on the
validation set. They should therefore be viewed as conservative estimates of the actual computational cost of training DynATS. In particular, two factors could substantially reduce the required wall-clock time. First, the selected sampler may reach its best validation performance before the final ES generation, in which case training could in principle be terminated earlier. Second, reducing the frequency of center evaluations or the size of the validation set would lower the overall runtime. We retain the full protocol here to report the computational cost of the experiments as actually conducted.

\subsubsection{Deployment overhead}

Once trained, DynATS adds little computational overhead to MTRL training.
Its input features are constructed from statistics already available from
the collected PPO data. The only additional environment interactions are random-policy episodes used to estimate the lower performance references $J_i^{\mathrm{rand}}$ at the beginning of each run: $1000$ episodes per task on Meta-World10, i.e. $5\%$ of the $100$M-step training budget, and $32$ episodes per task on MuJoCo6, i.e., $0.19$M interactions. DRATS uses the same references and therefore incurs the same cost. This calibration is not strictly necessary: using running statistics instead, without any random-policy episodes, leads to similar performance and sampling behavior on Meta-World10 (Appendix~\ref{app:mt10_reference_sensitivity}).

The sampler overhead consists primarily of feature construction and a forward pass through the frozen Transformer.

To quantify this cost independently of environment and PPO runtime, we measure the latency of the task-sampling update using the Meta-World10
deployment configuration. We use 20 seeds and 10 tasks, matching the tensor shapes used in the full experiment. We exclude JAX compilation through warm-up and report median latency on an NVIDIA H200 on Table~\ref{tab:deployment_compute}.

\begin{table}[h]
    \centering
    \small
    \caption{Isolated task-sampler latency for the Meta-World10 deployment
    configuration. Values are median latency with the interquartile range
    in brackets. The final column projects the direct sampler computation
    over the complete $100$M-step evaluation protocol of Meta-World10.}
    \label{tab:deployment_compute}
    \begin{tabular}{lccc}
        \toprule
        Sampler & Latency / decision & Projected total \\
        \midrule
        Uniform & -- & $0$ s \\
        DRATS   & $1.16$ ms $[0.84,1.20]$ & $1.16$ s \\
        DynATS  & $7.14$ ms $[6.13,7.33]$ & $7.14$ s \\
        \bottomrule
    \end{tabular}
\end{table}

Even though a DynATS update is more computationally expensive than a DRATS update, both costs are negligible relative to environment collection and PPO optimization. For example, our Meta-World10 experiments (20 parallel seeds on the same H200 GPU) took anywhere from $15-18$ hours, depending on concurrent CPU and GPU usage.

\subsection{Sensitivity to Return References (GridWorlds)}
\label{app:reference_perturbation}

DynATS is meta-trained with exact references but deployed with estimated ones. To isolate the effect of this mismatch, we deploy the GridWorlds-trained sampler on the $32$ held-out GridWorlds test sets ($T=5$, $50$ PPO seeds each), where exact bounds are available, and perturb the references used to compute its input features. With $\Delta_i=J_i^{\mathrm{ref}}-J_i^{\min}$, we consider (i) independent per-task noise on both bounds, $J_i^{\min}+\delta\Delta_i u_1$ and $J_i^{\mathrm{ref}}+\delta\Delta_i u_2$ with $u_1,u_2\sim U[-1,1]$ and $\delta\in\{0.1,0.25,0.5\}$; (ii) an underestimated ($-25\%$) or overestimated ($+50\%$) upper reference; (iii) an overestimated lower reference ($+25\%$); and (iv) running minimum and maximum returns without references. Performance is always measured with the exact bounds. We also apply the same perturbations to DRATS, which uses the same references.

Table~\ref{tab:reference_perturbation} shows that DynATS is robust to moderate reference errors: per-task noise of up to $\pm25\%$ and systematic misestimation of a single bound change its AUC by at most $0.0011$ ($\leq0.13\%$). Large errors reduce AUC by $0.004$ ($\pm50\%$ noise) and running statistics by $0.006$. DRATS is affected similarly, and the difference between DynATS and DRATS is not significant under any perturbation. Moderate perturbations modify the sampling distribution comparably to different PPO seeds, and even larger changes have only small effects on performance.

\begin{table}[h]
\centering
\small
\caption{Effect of noisy input references on GridWorlds ($T=5$). $\Delta$AUC is relative to exact references (DynATS: $0.7908$, DRATS: $0.7900$), with paired $95\%$ bootstrap CIs over task sets. TV is the mean total-variation distance between sampling distributions under perturbed and exact references. For reference, the TV between different PPO seeds under exact references is $0.13$ (DynATS) and $0.08$ (DRATS).}
\label{tab:reference_perturbation}
\begin{tabular}{lcccc}
\toprule
& \multicolumn{2}{c}{DynATS} & \multicolumn{2}{c}{DRATS} \\
\cmidrule(lr){2-3}\cmidrule(lr){4-5}
Condition & $\Delta$AUC & TV & $\Delta$AUC & TV \\
\midrule
Noise $\pm10\%$ & $-0.0007$ {\scriptsize $[-0.002, +0.001]$} & $0.11$ & $+0.0010$ {\scriptsize $[-0.000, +0.002]$} & $0.07$ \\
Noise $\pm25\%$ & $-0.0008$ {\scriptsize $[-0.002, +0.001]$} & $0.14$ & $-0.0000$ {\scriptsize $[-0.002, +0.002]$} & $0.10$ \\
Noise $\pm50\%$ & $-0.0041$ {\scriptsize $[-0.007, -0.001]$} & $0.19$ & $-0.0029$ {\scriptsize $[-0.006, +0.000]$} & $0.16$ \\
Upper $-25\%$ & $-0.0011$ {\scriptsize $[-0.002, +0.000]$} & $0.12$ & $-0.0001$ {\scriptsize $[-0.002, +0.001]$} & $0.08$ \\
Upper $+50\%$ & $-0.0003$ {\scriptsize $[-0.002, +0.001]$} & $0.10$ & $+0.0003$ {\scriptsize $[-0.001, +0.001]$} & $0.07$ \\
Lower $+25\%$ & $-0.0004$ {\scriptsize $[-0.002, +0.001]$} & $0.10$ & $+0.0012$ {\scriptsize $[-0.001, +0.004]$} & $0.09$ \\
Running & $-0.0061$ {\scriptsize $[-0.011, -0.001]$} & $0.22$ & $-0.0057$ {\scriptsize $[-0.009, -0.002]$} & $0.17$ \\
\bottomrule
\end{tabular}
\end{table}

\newpage
\section{Details on Experimental Results}
\label{app:experiment_details}

\subsection{Capturing Inter-Task Dynamics}
\label{app:task_dynamics}

\paragraph{Synthetic Benchmark.}
We consider $T=5$ tasks over $N=100$ sampling decisions. At epoch $t$,
the sampler selects a sampling distribution $q_t\in\Delta^{T-1}$. We define
the cumulative normalized allocation to task $j$ as
\begin{equation}
    x_j(t)
    =
    \frac{T}{N}\sum_{\tau=1}^{t}q_{\tau,j},
\end{equation}
such that uniform sampling gives $x_j(N)=1$ for every task. The return of
task $i$ is
\begin{equation}
    J_i(t)
    =
    \operatorname{clip}
    \left[
        1-\exp\left(
            -\sum_{j=1}^{T} W_{ij}x_j(t)^{p_j}
        \right),
        0,1
    \right].
    \label{eq:synthetic_return}
\end{equation}
Here, $W_{ij}$ controls how samples allocated to task $j$ affect task $i$:
$W_{ij}>0$ represents positive transfer and $W_{ij}<0$ represents
interference. The exponent $p_j$ controls how quickly the effect of sampling
task $j$ develops. Consequently, the performance of every task depends on
the complete allocation history across the task set.

Each task set corresponds to a different pair $(W,p)$. We sample
$W_{ii}\sim U[0.5,1.2]$ and $p_i\sim U[0.6,1.8]$. Each structure contains
one or two randomly located positive-transfer edges with magnitude
$U[0.6,1.4]$. With probability $0.6$, a receiving task is made primarily
dependent on its donor by replacing its diagonal entry with a value sampled
from $U[0.05,0.30]$. With probability $0.7$, we additionally add
a negative-transfer edge with magnitude $-U[0.2,0.6]$. Finally, the complete
matrix is calibrated such that all tasks can jointly reach return $0.75$ after $75\%$ of the available allocation budget, a threshold used to ensure that all tasks are learnable.

We generate three fixed datasets from this distribution:
256 task sets for ES training, 32 for validation and checkpoint selection,
and 256 for final testing.

\paragraph{Oracle.}
Because Equation~\ref{eq:synthetic_return} is differentiable with respect to the
allocation, we train an oracle that directly optimizes the complete sequence of sampling distributions for each test task set.
The oracle has privileged access to $(W,p)$ and maximizes the same AUC objective used to train DynATS, subject to the same minimum task-probability
constraint. Its optimization hyperparameters are reported in Appendix~\ref{app:hyperparameters}.

\paragraph{Learned Sampler Architectures.}
We compare three permutation-equivariant learned samplers. All use the input
features defined in Appendix~\ref{app:input_features} and produce one scalar
logit per task.

For the \textbf{Linear} sampler, given the task representation $h_i$,
\begin{equation}
    \ell_i
    =
    w^\top h_i
    +
    u^\top\left(
        \frac{1}{T}\sum_{j=1}^{T}h_j
    \right)
    +b.
\end{equation}

The \textbf{DeepSets} sampler replaces this linear mapping with a nonlinear
permutation-equivariant block,
\begin{equation}
    z_i
    =
    \operatorname{GELU}
    \left(
        Ah_i
        +
        B\frac{1}{T}\sum_{j=1}^{T}h_j
    \right),
\end{equation}
followed by layer normalization and a shared scalar output head.

All models (Linear, DeepSets and Transformer) receive the complete $H=100$ history of input features. The Transformer uses the architecture described in Appendix~\ref{app:transformer_arch}.

\subsection{Multi-Task Sampler}
\label{app:multi_task}

\paragraph{Chain Benchmark.}
\textit{Chain} consists of four deterministic tasks with four discrete
actions. We refer to the two simpler tasks as \emph{Donors} and the two more
difficult tasks as \emph{Recipients}. The environment observation consists
of a one-hot encoding of the current cue and the normalized position in the
chain. The shared PPO policy is additionally conditioned on a one-hot task
identifier. The cue-to-action mapping is
\[
\begin{aligned}
0 &\rightarrow 0, &
1 &\rightarrow 1, &
2 &\rightarrow 2, \\
3 &\rightarrow 3, &
4 &\rightarrow 3, &
5 &\rightarrow 1.
\end{aligned}
\]

The two donor tasks have length eight. Donor A alternates cues $(0,1)$ and
Donor B alternates $(2,3)$. An incorrect action moves the agent back by one
position. The recipient tasks have length twelve. Recipient A starts with the same
eight-step prefix as Donor A and appends $(4,2,4,2)$, while Recipient B
starts with the Donor B prefix and appends $(5,0,5,0)$. Any incorrect action
in a recipient resets the chain to its beginning. The shared prefixes therefore create two
explicit transfers,
\[
    \text{Donor A}\rightarrow\text{Recipient A},
    \qquad
    \text{Donor B}\rightarrow\text{Recipient B}.
\]

Rewards are designed such that the recipients are initially difficult to
learn directly and normalized to one. Completing
a task gives terminal reward $0.75$, while the remaining $0.25$ is distributed for single-step successes. Every donor position is rewarded (giving $0.25/8$), while for the recipients only the final four positions are rewarded (giving $0.25/4$). Therefore, a randomly initialized policy must execute the complete prefix before receiving any recipient-specific learning signal (which incentivizes learning the donor tasks first).

\paragraph{Reference Curriculum.}
For diagnosis, we additionally include a hand-specified curriculum. It uses
sampling probabilities
$(0.48,0.48,0.02,0.02)$ for the two donors and two recipients, respectively,
until both donors reach return $0.9$. It then switches to
$(0.02,0.02,0.48,0.48)$. This curriculum is not used to train DynATS and is
included only as a structured reference for this benchmark.

\subsection{Same-Domain Generalization}
\label{app:same_benchmark}

For both domains, DynATS is trained on task sets containing $T=5$ tasks
and evaluated zero-shot on previously unseen task sets with
$T\in\{5,10\}$. ES training draws task-set seeds from
$[10^6,2\cdot10^6)$, checkpoint selection uses 32 validation task sets with
seeds $0,\ldots,31$, and final evaluation uses 32 held-out task sets with
seeds $10^7,\ldots,10^7+31$.

\paragraph{GridWorld Domain.}
We adapt a slightly modified version of the procedural \emph{all} GridWorld
distribution used by \citet{jackson2024discovering,OPEN}. Each task is
independently sampled from the distribution summarized in
Table~\ref{tab:gridworld_distribution}.

\begin{table}[h]
    \centering
    \small
    \caption{Procedural distribution used to sample GridWorld tasks.
    $U$ denotes uniform sampling (discrete for integer-valued parameters)
    and $U_{\log}$ uniform sampling in log-space.}
    \label{tab:gridworld_distribution}
    \begin{tabular}{ll}
        \toprule
        Parameter & Distribution \\
        \midrule
        Grid side length $g$        & $U[4,10]$ \\
        Number of active objects $K$& $U[1,5]$ \\
        Episode horizon $H$         & $U[20,199]$ \\
        Reward of object 1          & $U[0,1]$ \\
        Reward of remaining objects & $U[-1,1]$ \\
        Termination probability     & $U_{\log}[10^{-2},1]$ \\
        Respawn probability         & $U_{\log}[10^{-3},10^{-1}]$ \\
        \bottomrule
    \end{tabular}
\end{table}

For each task, 15 wall locations are sampled without replacement from the
maximum $10\times10$ grid. When $g<10$, only walls falling within the
active grid are present. The agent and the $K$ active objects
are initialized in different non-wall cells. Collecting an object produces its associated reward and
removes it from the grid. A previously collected object may subsequently respawn according
to its respawn probability. When object $i$ is collected, the episode may terminate with its sampled termination probability. Otherwise, it continues until the horizon $H$ is reached.

For every sampled task, we compute the exact finite-horizon minimum and
maximum expected returns by dynamic programming. These provide the
task-specific values $J_i^{\min}$ and $J_i^{\mathrm{ref}}$ used for
performance normalization. During ES training each task set contains five
independent tasks from this distribution. The same frozen sampler is
additionally evaluated on task sets containing ten independently sampled
tasks.

\paragraph{XLand Domain.}
We construct a task distribution from
XLand-MiniGrid, using \texttt{XLand-MiniGrid-R1-9x9}. Rather than generating new rulesets during
ES training, we first generate a fixed dataset of 1,000 unique rulesets from which we sample MTRL task sets. Rulesets are generated using the XLand ruleset generator. For every ruleset,
the dependency-chain depth is sampled uniformly from $\{0,\ldots,4\}$. Since our shared MTPPO policy is feed-forward and the inner PPO runs must remain relatively short to make ES training tractable, we exclude tile-relative operations, which were particularly difficult to learn under this setting during preliminary experiments. Consequently, goals require the agent either to hold an object or to satisfy an agent--object spatial relation. 

The resulting 1,000 rulesets are split
into 700 training, 150 validation, and 150 test rulesets using a fixed seed. Consequently, no ruleset can occur in more than one split. ES training
samples task sets only from the training set, checkpoint selection and baseline validation use the validation set, and final evaluation uses only
the held-out test set. For a task-set, $T$ rulesets are sampled independently, with replacement, from the corresponding set and instantiated in \texttt{XLand-MiniGrid-R1-9x9}. We use $T=5$ during ES training and evaluate
the frozen sampler with $T\in\{5,10\}$. Episodes have a maximum length of 200 environment steps and use the native sparse XLand reward.

\paragraph{Evaluation Protocol.}
DynATS checkpoints are selected only using the validation task sets and are
then frozen. For the adaptive heuristic baselines, the results reported in the main comparison use task-set-specific hyperparameters: for each
held-out task set, baseline hyperparameters are optimized using a gridsearch. The searched hyperparameters are given in Appendix~\ref{app:hyperparameters}.

\subsection{Cross-Domain Generalization}
\label{app:cross_benchmark}

For the cross-domain experiments, we deploy the DynATS sampler trained on the
GridWorld distribution directly on two substantially different
continuous-control MTRL benchmarks: MuJoCo6 and Meta-World10. The DynATS
parameters remain frozen throughout these experiments. No ES optimization or
finetuning is performed on either target benchmark. We compare against
uniform sampling and DRATS.

\paragraph{MuJoCo6.}
MuJoCo6 consists of six continuous-control locomotion tasks: Swimmer, Hopper,
HalfCheetah, Walker2d, Ant, and Humanoid. The tasks differ in both observation
and action-spaces. We therefore use task-specific actor and critic input layers and task-specific output heads, while sharing the intermediate
hidden layers across all six tasks. Each episode has a maximum length of 1,000 environment steps.

For task-sampling normalization, the lower reference
$J_i^{\mathrm{rand}}$ is estimated from random-policy episodes at the
beginning of each run. The upper reference $J_i^{\mathrm{ref}}$ is the
maximum single-episode return observed for task $i$ so far. Both DRATS and
DynATS use these references to construct their normalized performance
signals. DynATS then feeds the resulting generic task-level features through
the frozen GridWorld-trained Transformer, whereas DRATS applies its normalized-gap prioritization rule.

\paragraph{Meta-World10 and Meta-World50.}
Meta-World10 and Meta-World50 contain ten and fifty robotic manipulation tasks with common
observation and action spaces. We use a task-conditioned shared actor and critic with
task-specific output heads. Episodes have a fixed length of 500 environment
steps, and aggregate performance is measured using success rate.

Following DRATS, the upper return
reference for every task is initialized to 5000. Once the observed success
rate of task $i$ exceeds $0.5$, its reference is permanently switched to
the maximum single-episode return observed for that task and is subsequently
updated as a running maximum. The lower reference $J_i^{\mathrm{rand}}$ is
estimated from random-policy episodes. As in MuJoCo6, DynATS receives the
corresponding normalized generic features and directly predicts the task
distribution without target-domain optimization.

\subsection{Distillation of a Shared Sampler}
\label{app:distillation}

We train a single Transformer sampler on five-task sets from GridWorlds and XLand using the frozen DynATS specialist for each domain as its teacher. At each sampling decision, both the teacher and student receive learning statistics from the same PPO run. The student receives the task-level features in Table~\ref{tab:sampler_inputs} without a domain identifier.
During distillation round $r$, the sampling distribution for subsequent rollouts is
\[
    q_{n+1}^{\mathrm{collect}}
    = \beta_r q_{n+1}^{\mathrm{teacher}}
    + (1-\beta_r)q_{n+1}^{\mathrm{student}}.
\]
We decrease $\beta_r$ linearly from $1$ to $0$ over the distillation rounds. After each round, we add the observed histories and teacher distributions to a replay buffer and update the student by minimizing the KL divergence
from the teacher to the student, drawing equally from the two domains. We select the checkpoint with the lowest mean validation KL across domains on validation runs controlled entirely by the student.

The student uses a history window of $H=50$ and makes $50$ decisions at evenly spaced points over the PPO training budget. We space the decisions evenly over the training budget so that successive tokens in the student's history are separated by the same fraction of training ($1/50$) in every deployment. This gives the student a common temporal scale across domains with different numbers of PPO epochs and environment interactions. During distillation, we query the teachers at the same decision times. This corresponds to one decision per PPO epoch in GridWorlds and one every two epochs in XLand. On Meta-World10, the student makes one decision every $2$M environment
steps over the $100$M-step training budget. We aggregate learning statistics between decisions and hold the sampling distribution fixed over each interval.

\subsection{Input Feature Ablations}
\label{app:input_ablation}

The input-feature experiments use the same task distributions, Transformer
architecture, PPO protocol, ES optimization settings, and training/validation splits as the corresponding full GridWorld and XLand experiments. Every ablated sampler is trained from scratch and differs from
the full model only in the features supplied to the Transformer.

We group the seven inputs from Table~\ref{tab:sampler_inputs} into:
\emph{allocation} (\textsc{Relative Allocation} and
\textsc{Relative Cumulative Allocation}),
\emph{normalized performance} (\textsc{Performance} and
\textsc{Performance Change}),
\emph{relative performance} (\textsc{Relative Performance} and
\textsc{Relative Performance Change}), and
\emph{training proportion}. Each grouped ablation retains only the features
in one group. GridWorld results are averaged over three independently trained
ES samplers, whereas XLand uses one ES run due to its substantially greater
computational cost. Checkpoint selection uses the same held-out validation
sets as for the corresponding full model. 

\subsection{Baseline Sampling Strategies}
\label{app:baseline_samplers}

Uniform sampling keeps
\begin{equation}
    q_{n,i} = \frac{1}{T}
\end{equation}
for every task throughout training. The three adaptive baselines considered
in this work (DRATS, LPR and LP) instead differ only in the task-level priority signal $g_{n,i}$ they
construct. Given this signal, all three update the sampling distribution
using the same exponentiated-gradient mirror-ascent rule.

Specifically, let $u_i=1/T$ denote the uniform distribution. At sampling
step $n$, the adaptive baselines optimize the regularized objective
\begin{equation}
    \mathcal{L}(q_n)
    =
    \sum_{i=1}^{T} q_{n,i} g_{n,i}
    -
    \frac{1}{\eta}
    D_{\mathrm{KL}}(q_n\,\|\,u),
    \label{eq:baseline_objective}
\end{equation}
where $\eta>0$ controls the strength of the regularization toward uniform sampling.

We perform one exponentiated-gradient step on this objective,
\begin{equation}
    \tilde q_{n+1,i}
    \propto
    q_{n,i}
    \exp\left[
        \alpha
        \left(
            g_{n,i}
            -
            \frac{1}{\eta}
            \log\frac{q_{n,i}}{u_i}
        \right)
    \right],
    \label{eq:baseline_update}
\end{equation}
followed by normalization across tasks. Here, $\alpha$ is the mirror-ascent
step size. In all experiments we set $\alpha=\eta/2$ and tune $\eta$ using
the search spaces reported in Appendix~\ref{app:hyperparameters}.

Finally, we enforce a minimum sampling probability $m$ by mixing the
resulting distribution with the uniform distribution,
\begin{equation}
    q_{n+1,i}
    =
    m + (1-Tm)\tilde q_{n+1,i}.
    \label{eq:baseline_floor}
\end{equation}
This guarantees $q_{n+1,i}\geq m$ for every task and prevents permanent
task starvation.

The adaptive baselines differ only in their priority signals. DRATS uses
the normalized performance gap
\begin{equation}
    g^{\mathrm{DRATS}}_{n,i}
    =
    \max\left(
        \frac{
            J_i^{\mathrm{ref}}-\hat J_{n,i}
        }{
            \left|J_i^{\mathrm{ref}}-J_i^{\mathrm{rand}}\right|+\epsilon
        },
        0
    \right),
\end{equation}
and therefore assigns larger priority to tasks whose current performance is far from its reference value. LPR uses
\begin{equation}
    g^{\mathrm{LPR}}_{n,i}
    =
    \left|
        \hat J_{n,i}-\hat J_{n-1,i}
    \right|,
\end{equation}
prioritizing tasks whose performance is currently changing most rapidly.
Learning Potential instead uses
\begin{equation}
    g^{\mathrm{LP}}_{n,i}
    =
    \mathbb{E}\left[
        \left|\hat A_t\right|
        \mid i
    \right],
\end{equation}
the mean absolute GAE magnitude for transitions from task $i$, as a proxy
for the remaining policy-learning signal.

\newpage
\section{Hyperparameters}
\label{app:hyperparameters}

Unless otherwise stated, all learned samplers use the seven features in
Table~\ref{tab:sampler_inputs}. The Transformer uses one task-attention block
followed by one temporal-attention block. Each block uses pre-layer
normalization and a feed-forward layer of width $2d$ with GELU activation.
Temporal positions use fixed sinusoidal encodings. The output includes a
learned scalar temperature initialized to one and constrained to $[0.1,10]$.

\subsection{DynATS and ES Training}
\label{app:hparams_es}

Table~\ref{tab:es_hparams} summarizes the sampler architecture and
Evolution Strategies hyperparameters used in each experiment.

\begin{table}[h]
    \centering
    \small
    \caption{DynATS architecture and ES hyperparameters. ``Task'' denotes
    antithetic ES in which each perturbation pair receives an independently
    sampled task set; ``Seed'' denotes a fixed task set with independently
    sampled PPO randomness for each perturbation pair.}
    \label{tab:es_hparams}
    \begin{tabular}{lcccc}
        \toprule
        & Synthetic & Chain & GridWorld & XLand \\
        \midrule
        \multicolumn{5}{l}{\textit{Sampler architecture}} \\
        Number of tasks during training
            & 5 & 4 & 5 & 5 \\
        History length $H$
            & 100 & 60 & 50 & 100 \\
        Embedding dimension $d$
            & 16 & 16 & 16 & 16 \\
        Attention heads
            & 4 & 4 & 4 & 4 \\
        Attention order
            & Task$\rightarrow$Temp.
            & Task$\rightarrow$Temp.
            & Task$\rightarrow$Temp.
            & Task$\rightarrow$Temp. \\
        Minimum task probability
            & 0.05 & 0.02 & 0.05 & 0.05 \\
        \midrule
        \multicolumn{5}{l}{\textit{ES optimization}} \\
        Antithetic randomization
            & Task & Seed & Task & Task \\
        ES generations
            & 1000 & 250 & 250 & 200 \\
        ES population
            & 512 & 512 & 512 & 256 \\
        Perturbation std. $\sigma$
            & 0.03 & 0.03 & 0.03 & 0.03 \\
        $\sigma$ decay
            & 0.999 & 0.999 & 0.999 & 0.999 \\
        ES optimizer
            & Adam & Adam & Adam & Adam \\
        ES learning rate
            & 0.01 & 0.01 & 0.01 & 0.01 \\
        ES learning-rate decay
            & 1.0 & 0.999 & 0.999 & 0.999 \\
        Validation interval
            & 5 & 5 & 10 & 10 \\
        Independent ES runs
            & 3 & 3 & 3 & 1 \\
        \bottomrule
    \end{tabular}
\end{table}

For each antithetic pair, the positive and negative perturbations are
evaluated under the same task-set and PPO randomness, and the pairwise
winner/loser fitness is used to construct the ES update. Sampler fitness is
the AUC of mean normalized task performance.

Synthetic validation uses a fixed set of 32 validation task sets. Chain
validation evaluates the ES center using 64 PPO random seeds. GridWorld uses
32 held-out validation task sets with 50 PPO seeds per set, while XLand uses
32 held-out validation task sets with 20 PPO seeds per set.

\subsection{Inner-Loop MTPPO}
\label{app:hparams_mtppo}

Table~\ref{tab:mtppo_hparams} reports the MTPPO configuration used when
evaluating candidate samplers during ES training.

\begin{table}[h]
    \centering
    \small
    \caption{Inner-loop MTPPO hyperparameters used during DynATS training.}
    \label{tab:mtppo_hparams}
    \begin{tabular}{lccc}
        \toprule
        & Chain & GridWorld & XLand \\
        \midrule
        \multicolumn{4}{l}{\textit{Training protocol}} \\
        MTPPO epochs
            & 60 & 50 & 100 \\
        Rollout length
            & 24 & 200 & 200 \\
        Rollouts per PPO epoch
            & 16 & 15 & 50 \\
        Task conditioning
            & Yes & Yes & Yes \\
        Policy head
            & Shared & Shared & Shared \\
        Backbone
            & MLP & MLP & CNN \\
        Hidden dimensions
            & $128,128$ & $128,128$ & $128,128$ \\
        CNN channels
            & -- & -- & $16,32$ \\
        Activation
            & ReLU & ReLU & ReLU \\
        \midrule
        \multicolumn{4}{l}{\textit{PPO optimization}} \\
        PPO learning rate
            & $3\times10^{-4}$ & $3\times10^{-4}$ & $3\times10^{-4}$ \\
        Learning-rate annealing
            & No & No & No \\
        Discount $\gamma$
            & 0.99 & 0.99 & 0.99 \\
        GAE $\lambda$
            & 0.95 & 0.95 & 0.95 \\
        PPO clip
            & 0.2 & 0.2 & 0.2 \\
        Entropy coefficient
            & 0.01 & 0.01 & 0.01 \\
        Value coefficient
            & 0.5 & 0.5 & 0.5 \\
        Max.\ gradient norm
            & 0.5 & 0.5 & 0.5 \\
        PPO update epochs
            & 4 & 4 & 4 \\
        Minibatches
            & 10 & 10 & 10 \\
        Advantage normalization
            & Global & Per-task & Global \\
        \midrule
        \multicolumn{4}{l}{\textit{Sampler-fitness evaluation}} \\
        Fitness evaluation interval
            & 1 & 1 & 5 \\
        Evaluation episodes / task
            & 1 & 5 & 5 \\
        Evaluation policy
            & Greedy & Stochastic & Stochastic \\
        Performance references
            & $[0,1]$ & Exact DP & $[0,1]$ \\
        \bottomrule
    \end{tabular}
\end{table}

\subsection{Evaluation and Baseline Tuning}
\label{app:hparams_evaluation}

Table~\ref{tab:evaluation_hparams} summarizes the dataset splits and
hyperparameter search spaces used for the adaptive sampling baselines
DRATS, LP, and LPR. For all baselines, there are two hyperparameters: $\eta$ and $\alpha$. As in \citet{corrado2026distributionallyrobustmultitaskreinforcement}, we set $\alpha=\eta/2$ and sweep only over $\eta$. The baselines were finetuned for each individual set of tasks, using $20$ (Chain) and $100$ PPO seeds (Gridworlds and XLand) for each value of $\eta$. Final evaluations always use $100$ PPO seeds.

\begin{table}[h]
    \centering
    \small
    \caption{Task-set splits and hyperparameter tuning of the adaptive
    sampling baselines DRATS, LP, and LPR.}
    \label{tab:evaluation_hparams}
    \begin{tabular}{lcccc}
        \toprule
        & Synthetic & Chain & GridWorld & XLand \\
        \midrule
        Training task sets
            & 256 & 1 & Procedural & 700-rule dataset \\
        Validation task sets
            & 32 & 1 & 32 & 150-rule dataset / 32 sets \\
        Test task sets
            & 256 & 1 & 32 & 150-rule dataset / 32 sets \\
        Tasks per task set $T$
            & 5 & 4 & 5, 10 & 5, 10 \\
        \midrule
        Baseline $\eta$ search grid
            & $\{1,2,4,8,16,32\}$
            & $\{1,2,4,8,16\}$
            & $\{0.25,0.5, 1,2,4,8,16,32\}$
            & $\{0.25,0.5, 1,2,4,8,16,32\}$ \\
        \bottomrule
    \end{tabular}
\end{table}

\paragraph{Synthetic Oracle.}
The dynamic oracle is optimized independently for every synthetic test
structure using Adam for 500 optimization steps with learning rate $0.05$.
Its allocation is subject to the same minimum task probability of $0.05$
used by the learned samplers.

\subsection{Cross-Domain Evaluation}
\label{app:hparams_cross_domain}

Table~\ref{tab:cross_domain_hparams} reports the PPO and sampling
hyperparameters used when deploying the GridWorld-trained DynATS sampler on
MuJoCo6 and Meta-World10/50.

\begin{table}[h]
    \centering
    \small
    \caption{PPO and task-sampling hyperparameters for cross-domain evaluation.}
    \label{tab:cross_domain_hparams}
    \begin{tabular}{lccc}
        \toprule
        & MuJoCo6 & Meta-World10 & Meta-World50 \\
        \midrule
        \multicolumn{4}{l}{\textit{Training protocol}} \\
        Tasks & 6 & 10 & 50 \\
        Environment steps / seed & $100$M & $100$M & $100$M \\
        Episode horizon & 1000 & 500 & 500 \\
        Target transitions / PPO update & 384,000 & 100,000 & 500,000 \\
        Independent seeds & 10 & 20 & 10 \\
        \midrule
        \multicolumn{4}{l}{\textit{Policy architecture}} \\
        Policy hidden layers & $3\times256$ & $3\times400$ & $3\times400$ \\
        Activation & Tanh & ReLU & ReLU \\
        Task-specific output heads & Yes & Yes & Yes \\
        Task-specific input layers & Yes & No & No \\
        Per-task observation normalization & Yes & No & No \\
        Per-task value normalization & Yes & No & No \\
        Per-task advantage normalization & Yes & Yes & Yes \\
        \midrule
        \multicolumn{4}{l}{\textit{PPO optimization}} \\
        PPO learning rate & $10^{-4}$ & $5\times10^{-4}$ & $5\times10^{-4}$ \\
        Discount $\gamma$ & 0.99 & 0.99 & 0.99 \\
        GAE $\lambda$ & 0.95 & 0.95 & 0.95 \\
        PPO clip & 0.2 & 0.2 & 0.2 \\
        Entropy coefficient & 0.01 & 0.01 & 0.03 \\
        Value coefficient & 0.5 & 0.001 & 0.001 \\
        Max.\ gradient norm & 0.5 & 1.0 & 1.0 \\
        PPO update epochs & 16 & 16 & 16 \\
        Minibatches & 32 & 32 & 32 \\
        Adam $\epsilon$ & $10^{-5}$ & $10^{-5}$ & $10^{-5}$ \\
        \midrule
        \multicolumn{4}{l}{\textit{Task sampling}} \\
        DRATS $\eta$ & 4 & 8 & 3 \\
        DRATS $\alpha$ & 2 & 4 & 1.5 \\
        Minimum task probability & $1/24$ & $0.025$ & $0.005$ \\
        Random-policy episodes / task & 32 & 1000 & 1000 \\
        \bottomrule
    \end{tabular}
\end{table}

\end{document}

%% file: math_commands.tex
\usepackage{amsmath,amsfonts,bm}

\def\eqref#1{equation~\ref{#1}}

\def\1{\bm{1}}

\DeclareMathAlphabet{\mathsfit}{\encodingdefault}{\sfdefault}{m}{sl}
\SetMathAlphabet{\mathsfit}{bold}{\encodingdefault}{\sfdefault}{bx}{n}

